\documentclass[11pt]{fairmeta_rfs}

\usepackage{amsmath,amsfonts,bm}

\def\eqref#1{equation~\ref{#1}}

\def\1{\bm{1}}

\DeclareMathAlphabet{\mathsfit}{\encodingdefault}{\sfdefault}{m}{sl}
\SetMathAlphabet{\mathsfit}{bold}{\encodingdefault}{\sfdefault}{bx}{n}

\newcommand{\E}{\mathbb{E}}

\newcommand{\Var}{\mathrm{Var}}

\usepackage[utf8]{inputenc} 
\usepackage[T1]{fontenc}    
\usepackage{hyperref}       
\usepackage{url}            
\usepackage{booktabs}       
\usepackage{amsfonts}       
\usepackage{nicefrac}       
\usepackage{microtype}      

\usepackage{dpr}
\usepackage{fec}

\usepackage{threeparttable}
\usepackage{arydshln}
\usepackage{booktabs}
\usepackage{times}
\usepackage{epsfig}
\usepackage{graphicx}
\usepackage{amsmath}
\usepackage{amssymb}
\usepackage[english]{babel}
\usepackage{pdfrender}
\usepackage{mathtools}
\usepackage{enumerate}
\usepackage{subcaption}
\usepackage{makecell}
\usepackage{comment}
\usepackage{caption}
\usepackage{subcaption}
\usepackage{enumitem}
\usepackage{amsthm}
\usepackage{bm}
\usepackage{siunitx,tabularx,ragged2e} 
\usepackage{float}
\usepackage{pifont}
\usepackage{soul}
\usepackage{epstopdf}
\usepackage{blindtext}
\usepackage{fancyvrb}
\usepackage{multirow, booktabs}
\usepackage{cleveref}
\usepackage{hhline}
\usepackage{textcomp}
\usepackage{MnSymbol}
\usepackage{amssymb,fge}
\usepackage{setspace}
\usepackage{subcaption}
\usepackage{bbding}
\usepackage{hhline}
\usepackage{booktabs}
\usepackage{amssymb} 
\usepackage{makecell}
\usepackage{wrapfig}
\usepackage[dvipsnames,table]{xcolor}
\usepackage[most]{tcolorbox}
\usepackage{cleveref}
\usepackage{algorithm}
\usepackage{algpseudocode}

\usepackage{pifont}

\definecolor{CheckGreen}{HTML}{4F8A5B}
\definecolor{PartialOrange}{HTML}{A9824A}
\definecolor{CrossGray}{HTML}{7A7A7A}

\definecolor{featureblue}{HTML}{2563EB}
\definecolor{featureorange}{HTML}{D97706}
\definecolor{featuregreen}{HTML}{16803C}
\definecolor{featurepurple}{HTML}{7C3AED}
\definecolor{darkpurple}{HTML}{5306d9}
\definecolor{questiontitle}{HTML}{A59B52}
\definecolor{questionbg}{HTML}{FBFAF3}
\definecolor{questionline}{HTML}{D8D3B5}
\definecolor{questiongray}{HTML}{5F5F5F}
\definecolor{featblue}{HTML}{2563EB}
\definecolor{featorange}{HTML}{D97706}
\definecolor{featgreen}{HTML}{16803C}
\definecolor{featmagenta}{HTML}{C026D3}
\definecolor{StableBlueStrong}{RGB}{30, 110, 180}

\definecolor{softgreen}{HTML}{E5EFE6}
\definecolor{softyellow}{HTML}{F5F0E5}
\definecolor{softred}{HTML}{F3E8E8}
\definecolor{sofgray}{HTML}{F7F7F5}

\newcommand{\pmark}{\textcolor{PartialOrange}{\ding{51}}{\small\textcolor{PartialOrange}{\kern-0.7em\ding{55}}}}

\newcommand{\algacro}{RFS}

\newcommand{\gdsq}{g_\text{DSQ}}
\newcommand{\sech}{\text{Sech}}

\theoremstyle{plain}
\newtheorem{theorem}{Theorem}[section]

\newtheorem{lemma}[theorem]{Lemma}
\newtheorem{corollary}[theorem]{Corollary}
\theoremstyle{definition}

\title{Quantization Everywhere with Rotated\\ Fourier Surrogate}

\author[1]{
Meta AI
}
\affiliation[1]{Detailed author list at Appendix~\ref{sec:author_list}.}

\abstract{
Quantization is essential for efficient neural network deployment, whereas its optimization overwhelmingly relies on the Straight-Through Estimator (STE). However, STE discards the structure of the quantization operator by replacing its derivative with an identity mapping, resulting in a mismatch between the forward and backward passes that can fundamentally limit the achievable quality of quantized models. To address this limitation, we introduce Rotated Fourier Surrogate (\algacro), a unified framework that extends STE with a principled gradient estimator. \algacro{} analytically reflects the structure of quantization while remaining stable and computationally efficient. We further provide rigorous theoretical guarantees for \algacro, demonstrating well-conditioned gradients and favorable optimization properties. Moreover, \algacro{} is plug-and-play and incurs negligible computational overhead with our optimized kernel. We extensively evaluate \algacro{} across diverse quantization paradigms, spanning integer and floating-point quantization, weight and activation quantization, as well as quantization-aware training, quantization-aware distillation, and post-training quantization. Our experiments cover a broad spectrum of architectures, including large language models, diffusion language models, vision transformers, and convolutional neural networks, as well as diverse applications including generative recommendation, image classification, pre-training, and reasoning post-training. Across these diverse settings, \algacro{} consistently improves upon strong state-of-the-art quantization baselines, demonstrating its broad applicability across quantization paradigms, model architectures, and applications.
}

\date{\today}

\begin{document}
\pagestyle{plain}
\pagenumbering{arabic}

\maketitle

\section{Introduction}

Neural network quantization is essential for efficient deployment, spanning integer and floating-point formats, weight and activation quantization, and paradigms including quantization-aware-training (QAT), post-training-quantization (PTQ), and quantization-aware-distillation QAD~\citep{frantar2023gptq, xiao2023smoothquant, liu2024llmqat, du2024bitdistiller}. Despite these differences, they share a common challenge: discrete quantization must be optimized with continuous gradients. Since rounding is non-differentiable, the dominant Straight-Through Estimator (STE)~\citep{bengio2013ste, hubara2018quantized} replaces its derivative with identity. While simple and efficient, STE ignores the quantization structure, creating a \emph{forward--backward mismatch} that becomes increasingly problematic at low precision (e.g., sub-4-bit) and ultimately limits quantized model performance.

There exist several alternatives to hard quantization based on different relaxations. Methods using soft rounding, smooth approximations, stochastic, or quantization noise can provide richer gradient information than STE~\citep{gong2019dsq, diffq2022, sdq2022, semenov2025smooth}. However, these approaches often incur additional computational overhead and implementation complexity, are tailored to specific quantization settings, or suffer from sub-optimal optimization behavior due to ill-conditioned surrogate gradients. This naturally leads to the following question:

\begin{tcolorbox}[
    enhanced,
    colback=questionbg,
    colframe=questionline,
    boxrule=0.45pt,
    arc=1mm,
    left=2.5mm,
    right=2.5mm,
    top=1.5mm,
    bottom=1.5mm,
    before skip=4pt,
    after skip=4pt
]
\emph{Can we construct a quantization-aware gradient surrogate that explicitly captures the discrete structure of quantization and resolves the forward--backward mismatch of STE, while preserving the
\textcolor{featblue}{\textbf{simplicity}},
\textcolor{featorange}{\textbf{generality}},
\textcolor{featgreen}{\textbf{high performance}}, and
\textcolor{featmagenta}{\textbf{computational efficiency}}?}
\end{tcolorbox}
\vspace{1em}

\begin{figure}[t]
\centering
\includegraphics[width=\linewidth]{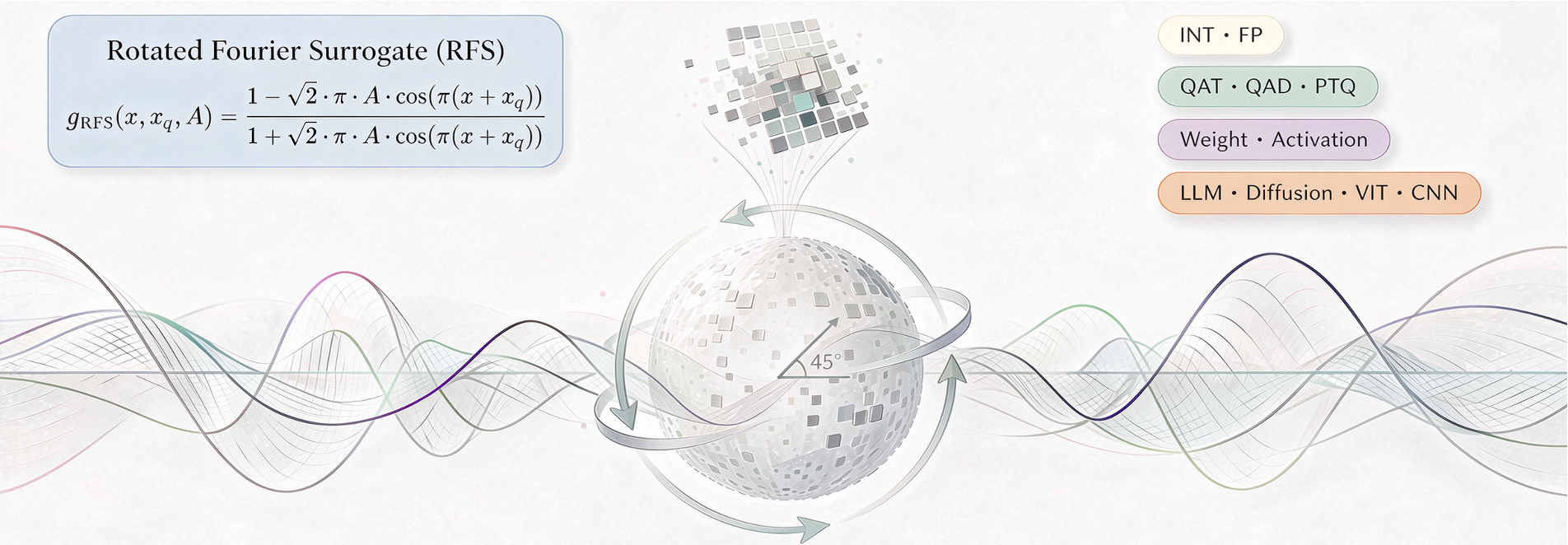}
\caption{\textbf{Overview of Rotated Fourier Surrogate (\algacro{}).} \algacro{} is simple and plug-and-play, applicable across a variety of quantization paradigms, model architectures, and applications to improve the quality of quantized models.}
\label{fig:overview_rfs}
\end{figure}
We answer this question with \textbf{Rotated Fourier Surrogate (\algacro{})}. At core, we geometrically observe that a $45^\circ$ coordinate rotation transforms the non-differential rounding function into a continuous periodic waves.
This rotated function admits an analytic Fourier representation, allowing the structure of rounding to be encoded into a smooth surrogate gradient.
Moreover, when the Fourier amplitude is set to zero, \algacro{} reduces exactly to STE.
Thus, \algacro{} can be viewed as a conceptually strict generalization of STE that continuously interpolates with a structured, quantization-aware gradient. \algacro{} is plug-and-play and broadly applicable across integer and floating-point quantization, weight and activation quantization, and different quantization optimization paradigms including QAT, QAD, and PTQ.

Our contributions are summarized as follows:

\begin{itemize}[leftmargin=10pt]
\item \textbf{A unified gradient surrogate for quantization.} We introduce the Rotated Fourier Surrogate (\algacro{}), which derives a structured surrogate gradient directly from a rotated Fourier representation of the rounding operator. \algacro{} conceptually generalizes STE, recovering it at zero Fourier amplitude.

\item \textbf{Unified integer/floating-point and weight/activation quantization.} \algacro{} adopts cross integer (INT) and floating-point (FP) quantization through a common locally normalized rounding formulation. For weights, \algacro{} gives heterogeneous element-wise gradient modulation. For activations, a normalized \algacro{} stabilizes gradients of shared quantization parameters.

\item \textbf{Well-conditioned and theoretically grounded.} We characterize \algacro{}'s conditioning as a function of its Fourier amplitude and derive an interpretable well-conditioned region. We also establish \algacro{}'s approximation advantage over STE and analyze its superior robust behaviror under gradient estimation with high variance against other STE alternatives, such as DSQ and EWGS.

\item \textbf{Broad applicability at negligible cost.} \algacro{} is a plug-and-play extension of STE. Experiments across QAT, QAD, and PTQ with INT and FP, weight and activation, over multiple model families, and diverse downstream tasks show consistent gains upon strong baselines with retained efficiency.
\end{itemize}

\section{Related Work and Preliminaries}\label{sec.preliminary}

We review preliminaries and related work, and defer discussion on additional works to Appendix~\ref{appendix:more_related_works}.

\textbf{Quantization} maps high-precision floating values (e.g., FP32 or FP16) into low-precision discrete representations (e.g., INT8 or INT4), thereby reducing both memory footprint and compute costs at inference time. Given a floating-point variable ${x}_\text{original}$ (e.g., weights or activations) and a target bit-width $b$, a quantizer $Q(\cdot)$ maps ${x}_\text{original}$ to a domain $[q_{\min}, q_{\max}]$.
Without loss of generality, quantization can be parameterized by a scaling factor $s \in \mathbb{R}^+$ and a zero-point $z \in \mathbb{Z}$:
\begin{equation}\label{eq:quant_forward}
\begin{split}
{x}_q = Q({x}_\text{original})\gets\mathrm{clip}\left(\mathrm{round}({x}_\text{original}/s) + z, q_{\min}, q_{\max}\right) = \mathrm{clip}\left(\mathrm{round}({x}) + z, q_{\min}, q_{\max}\right),
\end{split}
\end{equation}
where $\mathrm{round}(\cdot)$ denotes the round-to-nearest-integer operator, and $\mathrm{clip}(v, a, b) = \min(\max(v, a), b)$ enforces the feasible range constraint. We denote ${x} \triangleq {x}_\text{original}/s$ for simplicity.
Here, the scaling factor $s$ (also referred to as the quantization step size) determines the quantization resolution, while the zero-point $z$ governs the alignment between floating-point and integer domains.

\textbf{Straight-Through Estimator (STE).} The rounding operation in \autoref{eq:ste} is non-differentiable, with zero derivative almost everywhere, preventing informative gradients from being propagated through quantization. STE~\citep{bengio2013estimating}, widely used in QAT and PTQ, circumvents this issue by ignoring the rounding operation and approximating $\partial x_q/\partial x$ with an identity function. Accordingly, the gradient of the objective $\mathcal{L}$ with respect to $x$ is approximated as:
\vspace{-0.3em}
\begin{equation}
\frac{\partial \mathcal{L}}{\partial {x}}
= \frac{\partial \mathcal{L}}{\partial {x}_q} \cdot
{\fcolorbox{black}{white}{$\displaystyle
\frac{\partial {x}_q}{\partial {x}}
$}}_{\hspace{0.1em}\text{STE}}
\approx
\frac{\partial \mathcal{L}}{\partial {x}_q}.
\label{eq:ste}
\end{equation}
While simple and efficient, STE completely ignores the structure of the rounding operator, creating a substantial forward-backward mismatch that can lead to biased gradient updates, impaired convergence, and sub-optimal performance for the quantized models.

\begin{table}[t]
\centering
\small
\captionsetup{justification=centering, singlelinecheck=false}
\caption{
\textbf{
\small Overview of representative surrogate-gradient methods$^\dagger$ for quantization.}
}
\label{tab:method_comparison}
\resizebox{\linewidth}{!}{
\begin{tabular}{l|c|cccc}
\toprule
\textbf{Characteristic}
& \textbf{STE}
& \textbf{\algacro{}}
& \textbf{DSQ}
& \textbf{EWGS}
& \textbf{FDA-BNN} \\
\midrule
\rowcolor{yellow!8} \textbf{Formulation}
& $1$
&  $\frac{1-\sqrt{2}\pi A\cos(\pi(x+x_q))}
{1+\sqrt{2}\pi A\cos(\pi(x+x_q))}$
& $\frac{C}{2(1-\alpha)}\operatorname{sech}^2\left(C\frac{x-x_q}{s}\right)$
& $1+\delta\operatorname{sign}(\frac{\partial \mathcal{L}}{\partial x_q})(x-x_q)$
& $\frac{4\omega}{\pi}\sum_{k=0}^{K}
\cos((2k+1)\omega x)$
\\
\midrule
\textbf{Formulation Takeaway}
& Identity
& Rotated damped Fourier
& Soft quantization (\texttt{tanh})
& Gradient-dependent scaling
& Truncated directed Fourier \\

\textbf{Forward Mechanism}
& Exact rounding
& Exact rounding
& Soft rounding
& Exact rounding
& Binary sign \\

\midrule

\textbf{Smoothness}
& \cellcolor{softgreen!80}\textbf{Smooth}
& \cellcolor{softgreen!80}\textbf{Smooth}
& \cellcolor{softgreen!80}\textbf{Smooth}
& \cellcolor{red!10}Non-smooth near $\frac{\partial \mathcal{L}}{\partial x_q}=0$
& \cellcolor{softgreen!80}\textbf{Smooth for finite truncation} \\

\textbf{Hyperparameters}
& --
& \cellcolor{softgreen!80}\textbf{Amplitude $A$}
& \cellcolor{softgreen!80}\textbf{Sharpness $\alpha$}
& \cellcolor{softgreen!80}\textbf{Scaling factor $\delta$}
& \cellcolor{red!10}Frequency $\omega$, truncation $K$, NAM \\

\textbf{Implementation Changes}
& --
& \cellcolor{softgreen!80}\textbf{Backward only}
& \cellcolor{orange!10}Forward and backward
& \cellcolor{softgreen!80}\textbf{Backward only}
& \cellcolor{red!10}{Backward and NAM} \\

\textbf{Noise-Induced Gradient Bias}
& \cellcolor{softgreen!80}\textbf{None}
& \cellcolor{softgreen!80}\textbf{None}
& \cellcolor{softgreen!80}\textbf{None}
& \cellcolor{red!10}Present with gradient noise
& \cellcolor{red!10}Present with NAM \\

\textbf{Gradient Boundness}
& Constant
& \cellcolor{softgreen!80}\textbf{Bounded}
& \cellcolor{red!10}Unbounded as $\alpha\to0$
& \cellcolor{orange!10}Bounded upon finite $\delta$.
& \cellcolor{red!10} Unbounded as $K\to \infty$ \\

\textbf{Gradient Variance}
& Preserved
& \cellcolor{softgreen!80}\textbf{Bounded}
& \cellcolor{red!10}Can grow with $\alpha$
& \cellcolor{orange!10}Noise and error dependent
& \cellcolor{orange!10}Truncation and NAM dependent \\

\textbf{Computational Overhead}
& --
& \cellcolor{softgreen!80}\textbf{Near STE}
& \cellcolor{orange!10} Moderate
& \cellcolor{red!10}Low (fixed) / High (Hessian)
& \cellcolor{red!10}High (multi-order Fourier and NAM) \\

\textbf{Empirical Performance}
& \cellcolor{orange!10}Baseline

& \cellcolor{softgreen!80}\textbf{Strong in tested settings}
& \cellcolor{red!10}Setting-dependent
& \cellcolor{orange!10}Strong in low-noise settings
& \cellcolor{orange!10}Strong in BNNs \\

\textbf{Optimization Stability}
& \cellcolor{orange!10}Baseline
& \cellcolor{softgreen!80}\textbf{Stable in tested settings}
& \cellcolor{red!10}Sharpness-sensitive
& \cellcolor{orange!10}Noise-sensitive
& \cellcolor{red!10}Setting and NAM dependent \\

\textbf{Generality}$^\ddagger$
& \cellcolor{softgreen!80}\textbf{Multi-bit, INT/FP, W/A}
& \cellcolor{softgreen!80}\textbf{The same as STE}
& \cellcolor{orange!10}Primarily CNNs
& \cellcolor{orange!10}Primarily CNNs
& \cellcolor{red!10}Primarily binary networks \\

\textbf{Recovers STE}
& --
& \cellcolor{softgreen!80}\textbf{Yes ($A=0$)}
& \cellcolor{red!10}No
& \cellcolor{softgreen!80}\textbf{Yes ($\delta=0$)}
& \cellcolor{red!10}No \\
\bottomrule
\multicolumn{5}{l}{\dagger We express the backward gradients as $\frac{\partial\mathcal{L}}{\partial x}\approx\frac{\partial\mathcal{L}}{\partial x_q}g$, where $g$ denotes the surrogate multiplier. }\\
\multicolumn{5}{l}{\ddagger Technically, all surrogate-gradients could be applied across settings. Generality accounts for the settings with examined strong performance.}
\end{tabular}
}
\end{table}

\textbf{Alternatives to STE} improve gradient estimation through smooth relaxation, stochastic approximation, or gradient correction. Soft-surrogate methods such as DSQ~\citep{gong2019dsq} and related approaches~\citep{semenov2025smooth} replace rounding with parameterized \texttt{tanh} or \texttt{sigmoid} relaxations to capture richer quantization structure. However, increasingly sharp relaxations can lead to ill-conditioned optimization and introduce non-negligible computational overhead. Noise-based methods such as NICE~\citep{baskin2021nice} and DiffQ~\citep{defossez2021differentiable} approximate quantization errors with random noise, yielding smoother optimization but introducing train--deployment mismatch by replacing deterministic quantization with a distributional proxy. EWGS~\citep{lee2021network} retains hard quantization and corrects STE gradients using local quantization errors and gradient statistic. {However, EWGS relies on heuristic or approximate second-order information to determine its gradient scaling factor, potentially introducing substantial computational overhead. Moreover, since its gradient correction depends on both quantization errors and backpropagated gradients, it can be sensitive to gradient variance. For binary (1-bit) networks, FDA-BNN~\citep{xu2021learning} approximates the \texttt{sign} function using a truncated Fourier series in the original coordinate space, similarly to InvISP~\citep{xing2021invertible} in image compressor. However, these resulting derivative exhibits oscillations, being sensitive to small input perturbations. Its efficacy relies on addition learnable noise adaption module (NAM) and high Fourier order but incurs computational complexity and ill-conditioned behavior. These limitations are be addressed in \algacro{} by applying first-order Fourier approximation in a rotated coordinate system with damped amplitude.
Overall, as summarized in \autoref{tab:method_comparison}, the existing STE alternatives often face trade-offs among stability, efficiency, and fidelity. These motivate \algacro{} to explicitly reveal the periodic structure of rounding through rotation, yielding a simple, efficient, smooth and well-conditioned surrogate that can be seamlessly integrated into existing quantization frameworks.
}

\section{Rotated Fourier Surrogate}
\label{sec:method}

We propose \textbf{Rotated Fourier Surrogate (\algacro)}, a principled gradient surrogate to address the forward--backward mismatch of the Straight-Through Estimator (STE). \algacro{} builds on a key observation: a $45^\circ$ rotation turns the staircase rounding function into a continuous periodic function with an analytic Fourier representation, yielding a smooth, well-conditioned surrogate gradient (Section~\ref{sec:rfs_derivation}-\ref{sec:rfs_conditioning}). Notably, \algacro{} strictly generalizes the STE surrogate, recovering it as a special case. Unlike prior methods tailored to either integer or floating-point quantization, our \algacro{} formulation covers uniform integer and non-uniform floating-point representations in one framework (Section~\ref{sec:rfs_int_fp}). We instantiate it for both weight and activation quantization, and introduce a normalized variant that mitigates the gradient distortion caused by aggregation over heterogeneous activation distributions (Section~\ref{sec:rfs_weight_activation}).

\begin{figure}[t]
    \centering
   \includegraphics[width=.95\linewidth]{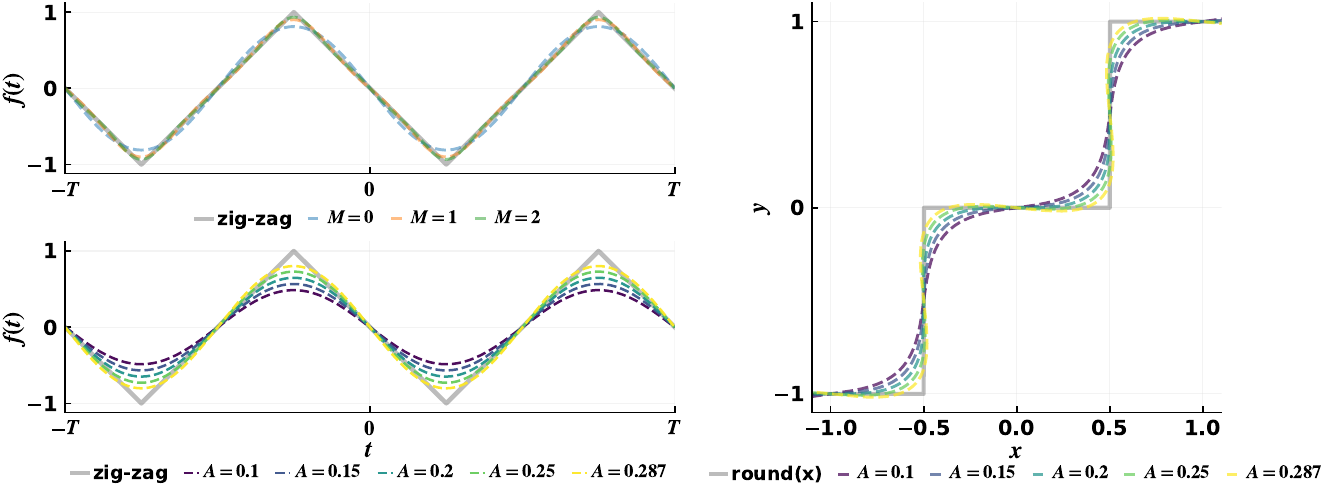}
    \caption{
    Rotated Fourier Surrogate (\algacro{}) under different orders and amplitudes.
    Higher orders improve approximation fidelity but increase computational complexity. A 1st order truncation ($M=0$) can already capture the essential structure while providing stable and efficient optimization.
    }
    \label{fig:fft_zigzag}
\end{figure}

\subsection{Rotated Fourier Surrogate Extends STE}
\label{sec:rfs_derivation}

\textbf{Coordinate Rotation.}
Consider the rounding relation $x_q=\operatorname{round}(x)$, where $x$ is the normalized pre-quantized variable defined in Section~\ref{sec.preliminary}. The graph of $x_q=\operatorname{round}(x)$ forms a staircase-shaped function and is discontinuous in the original $(x,x_q)$ coordinate system.

Our key observation is that applying a $45^\circ$ counterclockwise rotation transforms this staircase into a continuous and periodic piecewise-linear function. Specifically, we introduce the rotated coordinates $\left(t=(x+x_q)/\sqrt{2},\ f(t)=(x_q-x)/\sqrt{2}\right)$.
Under this transformation, the rounding function becomes a periodic triangle wave with fundamental period $T=\sqrt{2}$. The transformed function is expressed as
\begin{equation}
    f(t)
    =
    \frac{1}{2\sqrt{2}}
    \left(
        1
        -
        4
        \left|
            \left\{
                \frac{t-T/4}{T}
            \right\}
            -
            \frac{1}{2}
        \right|
    \right),
    \label{eq:rotated_round_func}
\end{equation}
where $\{\cdot\}$ denotes the fractional-part operator. The rotation therefore converts the discontinuous staircase-shaped quantizer into a continuous periodic signal whose structural information can be characterized analytically through Fourier analysis.

\textbf{Fourier Representation.}
Since the rotated rounding function in \autoref{eq:rotated_round_func} is periodic and square-integrable, it admits a Fourier series representation:
\vspace{-1em}
\begin{equation}
f(t)
=
-A
\sum_{m=0}^{\infty}
\frac{(-1)^m}{(2m+1)^2}
\sin\left(
    (2m+1)\sqrt{2}\pi t
\right),
\label{eq:rfs_fourier}
\vspace{-1em}
\end{equation}
where the exact Fourier representation corresponds to $A=\frac{2\sqrt{2}}{\pi^2}$. Rather than fixing $A$ to the exact Fourier amplitude, we treat it as a damping parameter that controls the strength of the rounding-aware modulation. As Section~\ref{sec:rfs_conditioning}, this damping directly controls the conditioning of the resulting surrogate gradient. $M$ is the truncation order. For practical computation, we truncate the Fourier expansion after $M+1$ components:
\begin{equation}
    f_M(t)
    =
    -A
    \sum_{m=0}^{M}
    \frac{(-1)^m}{(2m+1)^2}
    \sin\left(
        (2m+1)\sqrt{2}\pi t
    \right).
    \label{eq:rfs_fourier_truncated}
\end{equation}
Higher-order terms encode finer structural details of the rounding function, while low-order approximations provide a favorable trade-off between structural fidelity and computational efficiency.

\textbf{Inverse Rotation and Surrogate Gradient.}
We next map the Fourier representation back to the original $(x,x_q)$ coordinates. Substituting the truncated Fourier expansion and implicitly differentiating with respect to $x$ yields the \algacro{} surrogate gradient:
\vspace{-1em}
\begin{equation}
g_\text{RFS}(x,x_q, A, M)
    =
    \frac{
        1
        -
        A\sqrt{2}\pi
        \displaystyle\sum_{m=0}^{M}
        \frac{(-1)^m}{2m+1}
        \cos\left(
            (2m+1)\pi(x+x_q)
        \right)
    }{
        1
        +
        A\sqrt{2}\pi
        \displaystyle\sum_{m=0}^{M}
        \frac{(-1)^m}{2m+1}
        \cos\left(
            (2m+1)\pi(x+x_q)
        \right)
    }.
\label{eq:rfs_general}
\end{equation}
\vspace{-1em}

In practice, we use the first-order approximation with $M=0$, which already captures the essential structure of the rounding operator while introducing negligible computational overhead. This gives
\begin{equation}
\label{eq:rfs_first_order}
\fcolorbox{StableBlueStrong}{white}{$\displaystyle
    g_\text{RFS}(x,x_q,A)
    =
    \frac{
        1-\sqrt{2}\pi A\cos\left(\pi(x+x_q)\right)
    }{
        1+\sqrt{2}\pi A\cos\left(\pi(x+x_q)\right)
    }.
$}
\end{equation}

Accordingly, \algacro{} replaces the identity surrogate used by STE in the backward pass:
\vspace{-0.5em}
\begin{equation}
\frac{\partial \mathcal{L}}{\partial {x}}
= \frac{\partial \mathcal{L}}{\partial {x}_q} \cdot
{\fcolorbox{StableBlueStrong}{white}{$\displaystyle \frac{\partial {x}_q}{\partial {x}}$}}_{\hspace{0.1em}\text{\textcolor{StableBlueStrong}{\algacro{}}}}
\approx
\frac{\partial \mathcal{L}}{\partial {x}_q}\cdot g_\text{RFS}(x,x_q, A).
\label{eq:rfs}
\end{equation}
\vspace{-1.3em}

\textbf{STE as a Special Case.}
When $A=0$, \autoref{eq:rfs_first_order} reduces to $g_\text{RFS}(x,x_q, A=0)=1$, which exactly becomes the STE. Therefore, STE naturally emerges as a special case of \algacro{}, whereas $A>0$ introduces structured, quantization-aware modulation into the backward gradient.
\vspace{-0.3em}

\subsection{Well-Conditioned Surrogate Gradients}
\label{sec:rfs_conditioning}

\textbf{Effect of Amplitude.}
The amplitude $A$ controls the sharpness of \algacro{} and how closely it approximates the true rounding operator. When $A$ is small (approaching STE as $A \to 0$), the surrogate is overly smooth, which weakens its ability to capture the fine-grained structure and leads to biased or ineffective gradient signals.
Increasing $A$ improves approximation accuracy by bringing \algacro{} closer to the \texttt{round}. However, as it sharpens, it progressively inherits the pathological optimization behavior of rounding: gradients vanish over large regions and become unstable near discontinuities. This trade-off motivates the use of a damped amplitude to balance expressiveness and numerical stability.

\textbf{Well-Conditioned Surrogate Region.}
With the above discussion, we treat $A$ as a tunable parameter and determine its practical range via conditioning analysis~\citep{nocedal2006numerical}. Considering a similar condition number as the ratio of the largest to the smallest value of $g_{\mathrm{RFS}}$, we obtain
\begin{equation*}
\kappa  \coloneqq \frac{\max g_{\mathrm{RFS}}(\cdot,M)}{\min g_{\mathrm{RFS}}(\cdot, M)}
= \frac{1 + \sqrt{2}\pi A B_M}{1 - \sqrt{2}\pi A B_M}
\quad \Longrightarrow \quad
A = \frac{1}{\sqrt{2}\pi B_M} \cdot \frac{\kappa - 1}{\kappa + 1},
\end{equation*}
where $B_M=\sum_{m=0}^{M}\sin\!\left(\frac{(2m+1)\pi}{2(M+1)}\right)/(2m+1)$. Since $A$ increases monotonically with $\kappa$, imposing $\kappa \leq 100$ yields $0 \leq A \leq 0.2206$ under 1-st order of \algacro{} with $M=0$. By default, we choose the conservative conditioning number $\kappa$ as 10 associated with $A\approx 0.184$.

\textbf{Fixed Amplitude versus Dynamic Amplitude Scheduler.} Throughout this work, we focus on \algacro{} with a fixed amplitude. The optimal amplitude might vary across applications, model architectures, quantization precision, and optimization paradigm. Nevertheless, \algacro{} exhibits robust performance across a range of amplitudes within the well-conditioned surrogate region. A dynamic amplitude scheduler could potentially further improve the quality of quantized models, which we leave for future work.

\subsection{Fourier Order Study for \algacro{}}\label{sec:fourier_order}

\begin{wrapfigure}{r}{0.53\textwidth}
    \centering
    \vspace{-1.5em}
    \includegraphics[width=\linewidth]{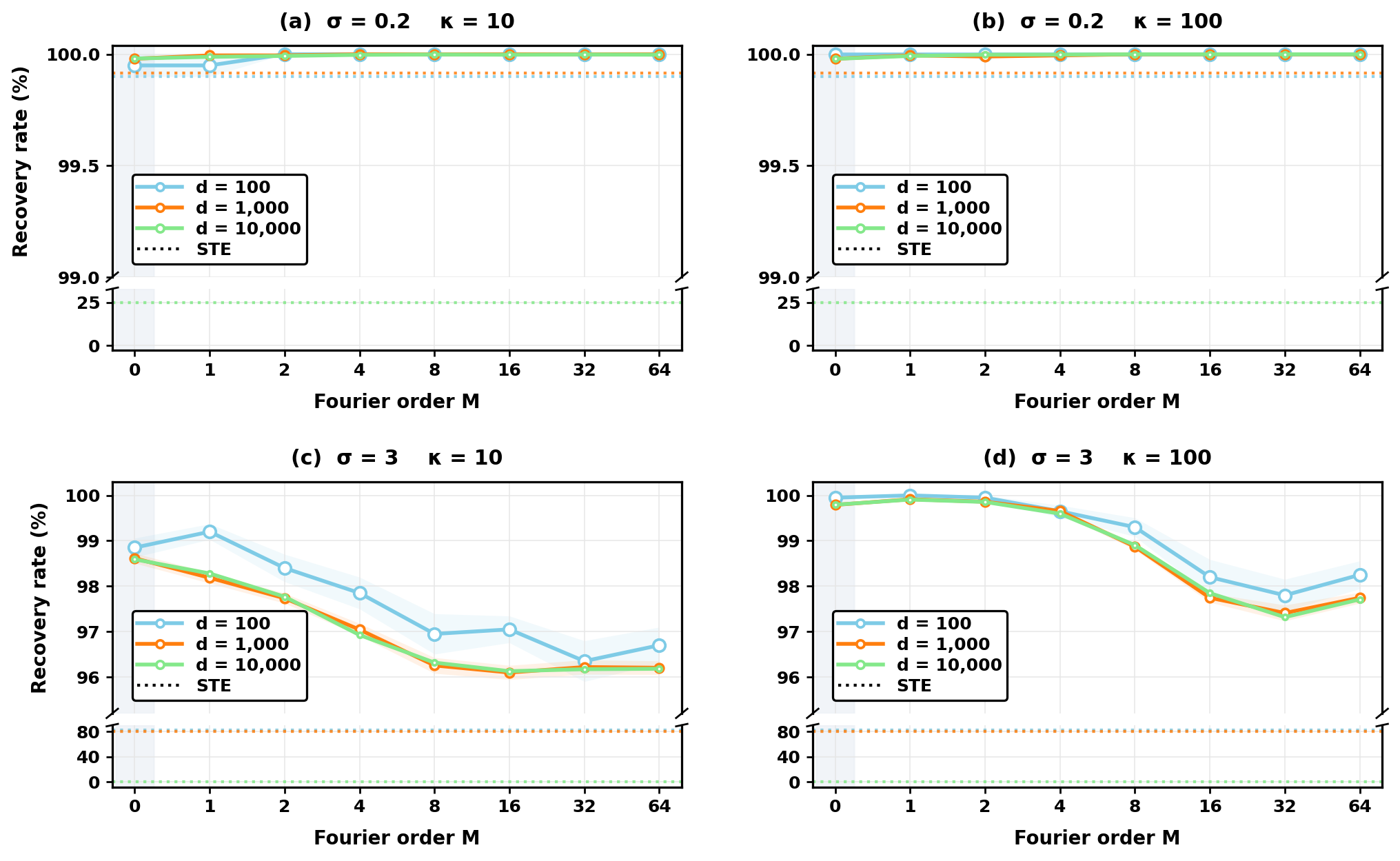}
    \caption{\vspace{-0.5em}{Fourier order $M$ on quantization recovery rate.}}
    \label{fig:fourier_order}
    \vspace{-0.5em}
\end{wrapfigure}
We adopt the first-order Fourier approximation ($M=0$) as the default to balance approximation fidelity, gradient smoothness, optimization stability, and computational efficiency. While higher-order provides a more accurate approximation of the rounding operator, they also introduce finer oscillatory, compromising gradient smoothness and optimization robustness. We further investigate the effect of Fourier order through controlled experiments to recover ground truth quantized solutions (details are present in Appendix~\ref{sec:noise_robustness}). As shown in~\autoref{fig:fourier_order}, higher orders (second order $M=1$) indeed improve the recovery rate at some situations. However, under stronger noise ($\sigma=3$), increasing $M$ generally reduces recovery. These observations suggest that higher approximation fidelity introduces additional smoothness issue. The first-order rotated Fourier surrogate with damped amplitude provides a favorable trade-off between structural fidelity, optimization robustness, gradient smoothness, and computational efficiency.

\subsection{Unified RFS for INT and Floating-Point Quantization}
\label{sec:rfs_int_fp}

We now show that \algacro{} is applicable for both INT and FP quantization with the same formulation. Considering an arbitrary ordered codebook $\mathcal C=\{c_1<c_2<\cdots<c_K\}$, for two adjacent $c_i$ and $c_{i+1}$, denote their local spacing by $\Delta_i=c_{i+1}-c_i$. Within this interval, we define the normalized pre-quantized variable used by \algacro{} as $x:=(x_\text{original}-c_i)/\Delta_i,  x_q=\operatorname{round}(x)$, where $x_\text{original}$ is the value in the original quantization domain.  For INT quantization, $\Delta_i$ is constant across the codebook. For FP quantization, $\Delta_i$ varies across representable values due to the exponent-mantissa structure, and~\autoref{eq:rfs_first_order} is applied locally to each pair of adjacent levels. Nevertheless, after normalization, both formats share the identical rounding relation $x_q=\operatorname{round}(x)$. Thus, the distinction between INT and FP quantization lies only in how the normalized variable $x$ is constructed: INT admits a global uniform normalization, whereas FP requires a local normalization determined by its non-uniform codebook spacing. Once expressed in the $(x,x_q)$ coordinates, \algacro{} remains unchanged.

\subsection{RFS for Weight and Activation Quantization}
\label{sec:rfs_weight_activation}

\textbf{Weight Quantization.} Every weight has its own quantization state, so \algacro{} injects an element-wise smooth scaling factor into the backward pass:
$
\frac{\partial \mathcal{L}}{\partial x_i}
\approx
\frac{\partial \mathcal{L}}{\partial x_{q,i}}
g_{\mathrm{RFS}}(x_i,x_{q,i},A).
\label{eq:rfs_weight}
$
where $g_{\mathrm{RFS}}$ is defined in~\eqref{eq:rfs_first_order}, making the backward signal quantization-aware.

\textbf{Activation Quantization.}
Activation quantization presents a different optimization structure. Instead of treating activation values themselves as learnable variables, quantization typically optimizes shared quantization parameters, such as the activation quantization step size. The gradient of such a parameter aggregates contributions from a large number of activation elements, e.g.,
\begin{equation}
\frac{\partial \mathcal{L}}{\partial s}
=
\sum_{i}
\frac{\partial \mathcal{L}}{\partial a_{q,i}}
\frac{\partial a_{q,i}}{\partial a_{i}}
\frac{\partial a_{i}}{\partial s}=\sum_{i}
\frac{\partial \mathcal{L}}{\partial a_{q,i}}
\frac{\partial a_{i}}{\partial s} g_\text{RFS}(a_i, a_{q,i}, A),
\label{eq:activation_scale_gradient}
\end{equation}
where $s$ denotes the quantization step size and $a$ is the activation and ${a}_q$ is the quantized instance. When \algacro{} is used in place of STE, each activation contribution is additionally modulated by its corresponding RFS scalar. Unlike weights, activation distributions may vary substantially across samples, tokens, and batches, and can contain pronounced outliers. Upon the aggregation of these heterogeneous activation signals, a small subset of atypical activations may induce large modulation and dominate the update. To mitigate this effect, we introduce a normalized RFS variant for activation quantization to normalize them by their empirical mean:
\begin{equation}
\fcolorbox{StableBlueStrong}{white}{$\displaystyle
g^{\text{act}}_\text{RFS}(a_i, a_{q,i}, A)=
\frac{
g_\text{RFS}(a_i,a_{q,i},A)
}{
\operatorname{StopGrad}\left(
\frac{1}{N}\sum_{j=1}^{N}
g_{\text{RFS}}(a_j,a_{q,j},A)
\right)
}.
\label{eq:normalized_rfs}
$}
\end{equation}
The normalized scalars satisfy
$
\frac{1}{N}\sum_{i=1}^{N}g^{\text{act}}_\text{RFS}(a_i, a_{q,i}, A)=1,
$
thereby preserving the average gradient scale while retaining the relative heterogeneity among individual activation signals.

\newpage
\section{Theoretical and Efficiency Analysis for \algacro{}}\label{sec:theorem}

\subsection{STE is a special case of \algacro{}}

We first compare STE and \algacro{} using surrogate approximations of the rotated rounding function (\autoref{eq:rotated_round_func}). Due to periodicity, we focus on a single period $[0,T]$ without loss of generality. As the rotated function is square-integrable, we conduct our analysis in the space $L^2([0,T])$.

\begin{theorem}\label{thm:best_L2_ste}
Let $f \in L^2([0,T])$ and let $f_M$ be the $M$th partial Fourier sum of the function $f$. Define the function space of trigonometric polynomials of degree at most $M$ by
\begin{equation*}
\mathcal{H}_M = \operatorname{span}\!\left\{
1,\,
\cos\!\left(\frac{2\pi k u}{T}\right),\,
\sin\!\left(\frac{2\pi k u}{T}\right)
\,:\,
1 \le k \le M
\right\}.
\end{equation*}
(i) $f_M$ is the unique minimizer of the $L^2$ approximation error over the space $\mathcal{H}_M$, i.e.,
\begin{equation*}
f_M=\text{argmin}_{h \in \mathcal{H}_M}
\|f - h\|_{L^2}.
\end{equation*}
(ii) For all $M \in \mathbb{N}$, the strict inequality
\begin{equation*}
\|f - f_M\|_{L^2} \leq \|f - f_0\|_{L^2}
\end{equation*}
holds if and only if at least one of the Fourier coefficients
$\alpha_1,\beta_1,\ldots,\alpha_n,\beta_n$ is nonzero.
\end{theorem}

\textbf{Remark I.} Proof is present at Appendix~\ref{sec:proof_ste_special_rfs}. Theorem~\ref{thm:best_L2_ste}(i) implies that the $M$th partial Fourier sum is the optimal $L^2$ surrogate of the rotated rounding function among trigonometric polynomials of degree at most $M$. For STE, the surrogate is restricted to constant functions. In contrast, \algacro{} admits surrogates from trigonometric polynomials of degree at most $M\in \mathbb{N}$, making STE a special case of \algacro{}.
Theorem~\ref{thm:best_L2_ste}(ii) implies that every partial Fourier sum of degree $M\geq 1$ has a strictly smaller $L^2$ approximation error than the constant-function surrogate.
Consequently, \algacro{} admits surrogate functions that are provably closer to the rotated rounding function than STE in the $L^2$ sense.

\subsection{Comparison between DSQ and \algacro{}}
We compare DSQ and \algacro{} in terms of gradient stability by analyzing the statistical properties of surrogate gradients over the clipping range. Our analysis focuses on the asymptotic regime in which the surrogate function closely approximates the rounding function.
\begin{theorem}\label{thm:asymptotic_dsq}
Let $g_{\emph{DSQ}}(\cdot;\alpha)$ and $g_{\emph{\algacro{}}}(\cdot;A)$ be the gradient surrogates of DSQ and \algacro{}, parameterized by $\alpha > 0$ and $A\in \left(0, 1/(\sqrt{2}\pi)\right)$, respectively. Let random variable $x$ be uniformly distributed on the interval $[l,u]$, i.e., $x \sim U(l,u)$. Consider the asymptotic regimes in which the surrogate functions move close to the rounding function. Then, the limits of the expectations satisfy
\begin{equation*}
\begin{aligned}
\lim_{\alpha \to 0^+}
\E_{x \sim U(l,u)}\!\left[g_{\emph{DSQ}}(x;\alpha)\right]
&= 1, \lim_{A \to \left(1/(\sqrt{2}\pi)\right)^-}
\E_{x \sim U(l,u)}\!\left[g_{\emph{\algacro{}}}(x;A)\right]
&= 4/\pi - 1,
\end{aligned}
\end{equation*}
and the limits of the variances satisfy
\begin{equation*}
\begin{aligned}
\lim_{\alpha \to 0^+}
\Var_{x \sim U(l,u)}\!\left[g_{\emph{DSQ}}(x;\alpha)\right]
&= \infty,
\lim_{A \to \left(1/(\sqrt{2}\pi)\right)^-}
\Var_{x \sim U(l,u)}\!\left[g_{\emph{\algacro{}}}(x;A)\right]
&= 16/(3\pi) - 16/\pi^2.
\end{aligned}
\end{equation*}
\end{theorem}

\begin{wrapfigure}{r}{0.55\linewidth}
\centering
\includegraphics[width=\linewidth]{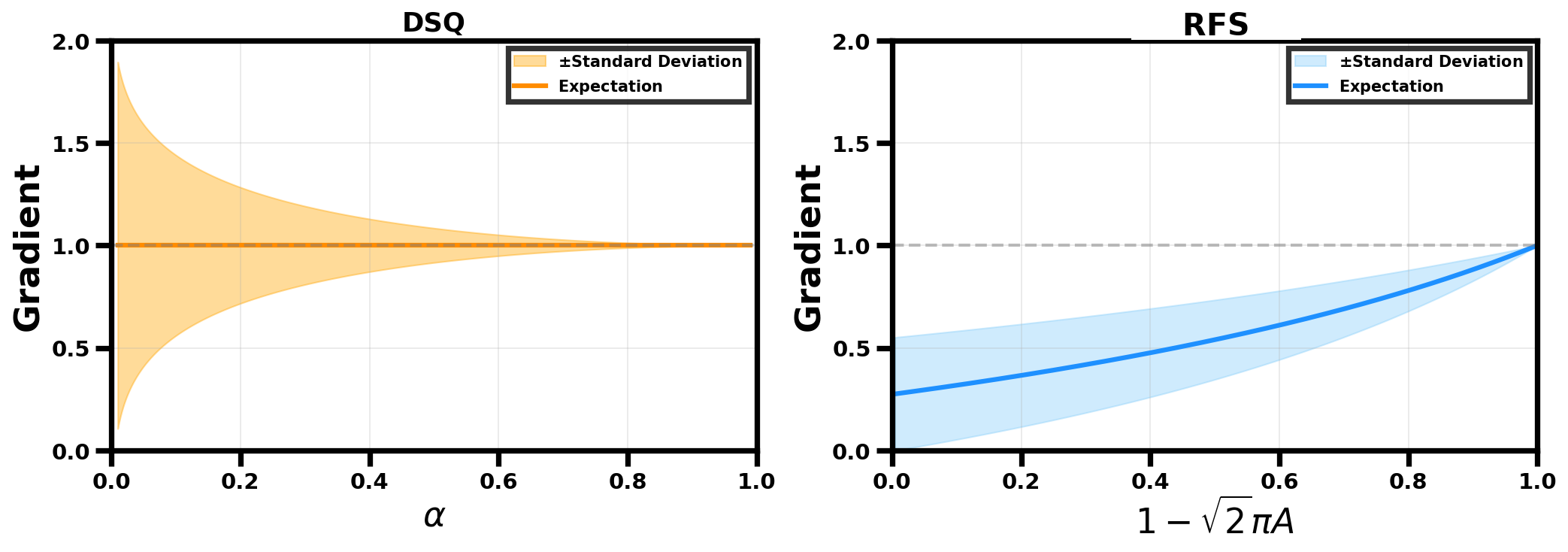}
\vspace{-1.5em}
\caption{
\textbf{Gradient spread of DSQ and \algacro{}.} As the surrogate
sharpens towards the rounding operator, DSQ exhibits exploding variance, while \algacro{} shows bounded variance.
}
\label{fig:exp-var-trend}
\vspace{-0.8em}
\end{wrapfigure}
\textbf{Remark II.} Proof is present in Appendix~\ref{appendix:thm_stability}. Theorem~\ref{thm:asymptotic_dsq} demonstrates a fundamental limitation of DSQ, i.e., DSQ's gradient variance diverges as it sharpens towards the rounding function, whereas \algacro{} maintains bounded variance ($\approx 0.076$) at maximum sharpness. This distinction directly impacts training  stability. Bounded variance ensures consistent gradient magnitudes, while divergent variance may cause gradient explosions. Therefore, gradient stability is a key advantage of \algacro{} over DSQ as presented in~\autoref{fig:exp-var-trend}.

\subsection{Comparison between EWGS and \algacro{} under Noisy Gradients}

EWGS~\citep{lee2021network} adjusts the gradient based on its sign and the quantization error. In particular, under a fixed scaling factor $\delta>0$, EWGS computes
$
\frac{\partial \mathcal{L}}{\partial x}=\frac{\partial \mathcal{L}}{\partial x_q}
\left(1+\delta\operatorname{sign}\left(\frac{\partial \mathcal{L}}{\partial x_q}\right)(x-x_q)\right).
$
We analyze how these two formulations behave under stochastic upstream gradient noise.

\begin{theorem}
\label{thm:ewgs_bias}
Suppose the upstream gradient follows a zero-mean Gaussian distribution  $\frac{\partial L}{\partial x_q}\sim\mathcal N(0,\sigma^2)$, where $\sigma>0$ denotes the gradient standard deviation. For EWGS with a fixed scaling factor $\delta>0$, the expected propagated gradient is
\begin{equation}
\mathbb E\left[\frac{\partial \mathcal{L}}{\partial x}; g_{\text{EWGS}}\right]=\delta\sigma\sqrt{\frac{2}{\pi}}(x-x_q).
\label{eq:ewgs_bias}
\end{equation}
In contrast, for \algacro{}, the expected propagated gradient satisfies $\mathbb{E}\left[\frac{\partial \mathcal{L}}{\partial x}; g_\text{\algacro{}}\right]=0$.
Consequently, EWGS introduces a nonzero variance-induced gradient bias whenever $x \neq x_q$, whose magnitude increases linearly with standard deviation $\sigma$. In contrast, \algacro{} preserves the mean property of the upstream gradient.
\end{theorem}

\textbf{Remark III.}
Theorem~\ref{thm:ewgs_bias} identifies a fundamental distinction between EWGS and \algacro{} under gradient estimate of high variance. Specifically, EWGS introduces a systematic gradient bias proportional to both noise standard deviation $\sigma$ and quantization error $|x-x_q|$. This bias induces an additional drift toward the current quantization level, regardless of the underlying optimization objective. In contrast, \algacro{} preserves the property of upstream gradient noise and avoids such variance-induced drift. In addition, EWGS is non-smooth at $\partial \mathcal{L}/\partial x_q=0$, while \algacro{} is smooth everywhere and well-conditioned nature.


\begin{figure}[t]
\centering
\includegraphics[width=\linewidth]{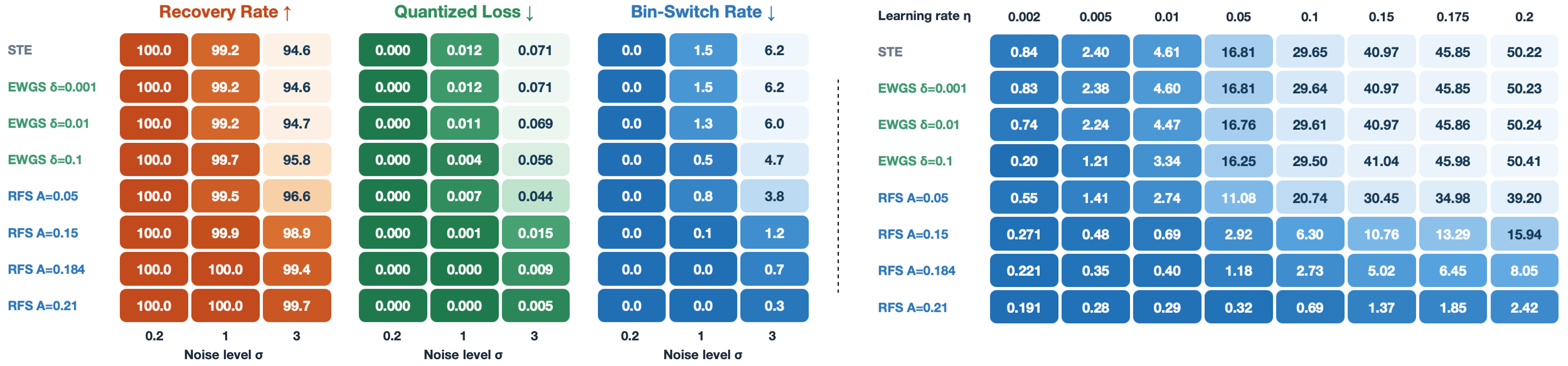}
\vspace{-1em}
\caption{
Robustness under stochastic gradient noise on
100-dimensional quadratic objectives.
We report quantization recovery rate ($\uparrow$),
quantized loss ($\downarrow$), and false-positive bin-switch
rate ($\downarrow$) across noise levels $\sigma$ on left-hand side, and false-positive bin-swtich rate across learning rates $\eta$ under fixed $\sigma=3$ on right-hand-side. \textbf{Darker} is the better.
}
\label{fig:noise_robustness}
\vspace{-0.8em}
\end{figure}

\begin{corollary}\label{corollary:bin-exit-prob}
For learning rate $\eta>0$, EWGS updates $x_\mathrm{EWGS}\gets x-\eta\left\{\frac{\partial \mathcal{L}}{\partial x_q}
\left(1+\delta\operatorname{sign}\left(\frac{\partial \mathcal{L}}{\partial x_q}\right)(x-x_q)\right)\right\}$. Suppose $\partial \mathcal{L}/\partial x_q\sim \mathcal{N}(0, \sigma^2)$, then the probability of quantization bin exit follows that
$$
\mathrm{Pr}_\mathrm{exit}(Q(x_\mathrm{EWGS})\neq Q(x))=\Phi_\mathrm{Near}\left(\frac{1/2+|x-x_q|}{\eta\sigma(1-\delta|x-x_q|)}\right) + \Phi_\mathrm{Far}\left(\frac{1/2+|x-x_q|}{\eta\sigma(1+\delta|x-x_q|)}\right),
$$
where $\Phi(a)=\mathrm{Pr}(Z>a)$ for a variable $Z\sim\mathcal{N}(0, 1)$ as the tail probability. $\Phi_\mathrm{Near}$ represents the probability that $x_\mathrm{EWGS}$ exits through the nearer boundary of quantization bin of $x$. $\Phi_\mathrm{Far}$ represents the probability that exits through the opposite farther boundary.
\end{corollary}

\textbf{Remark IV.}
Corollary~\ref{corollary:bin-exit-prob} indicates distinct behavirors of EWGS under gradient variance $\sigma^2$ and scalar $\delta$.
In particular, the increase $\sigma$ makes both $\Phi_\mathrm{Near}$ and $\Phi_\mathrm{Far}$ increase, leading to more bin-switch.
The role of gradient scalar $\delta$ of EWGS is mixed. In particular, when $\delta$ increases, the drift towards to current quantization level increased, resulting in $\Phi_\mathrm{Near}$ increase and $\Phi_\mathrm{Far}$ decrease. Since exiting from the far endpoint of bin is challenging when learning rate $\eta$ is small, we observe that the increase of $\delta$ makes a reduction of bin-switch. However, when learning rate increases, the increases of $\delta$ would result in more bin-switch instead.
Overall, Theorem~\ref{thm:ewgs_bias} and Corollary~\ref{corollary:bin-exit-prob} together indicate that \textcolor{darkpurple}{\emph{the performance and reliability of EWGS highly depends on the estimated gradient statistics and hyper-parameter selection, making it sensitive to different optimizer selection, model architectures, and applications.}}
Alhough its adapative variant could mitigate such sensitivity to some extent, it incurs significant computational overhead from the second-order information approximation (see Section~\ref{sec:efficiency_comparison}), prohibiting a convenient uses for large models. In contrast, \algacro{} provides a computationally efficient surrogate with analytical well-condition and robustness under varying gradient perturbations.

\textbf{Controlled Validation.} To examine the sensitivity of gradient variance and scalar on quantization, we construct a canonical quadratic problem with known ground truth quantized solution, initializing all variables within their optimal quantization bins (detailed in Section~\ref{sec:noise_robustness}). As~\autoref{fig:noise_robustness}, EWGS and \algacro{} perform comparably under low noise, whereas \algacro{} exhibits stronger robustness as noise increases. At $\sigma=3$, \algacro{} ($A=0.184$) achieves $99.36\%$ recovery versus $94.60\%$ for EWGS ($\delta=0.001$), while reducing quantized loss from $0.0709$ to $0.0089$ and false positive bin-switch rate from $6.20\%$ to $0.68\%$. These observations are consistent with Theorem~\ref{thm:ewgs_bias} and Corollary~\ref{corollary:bin-exit-prob} that EWGS introduces variance-dependent gradient drift.

\subsection{Efficiency Comparison}\label{sec:efficiency_comparison}

\begin{wrapfigure}{r}{0.6\textwidth}
    \centering
    \vspace{-2em}
    \includegraphics[width=\linewidth]{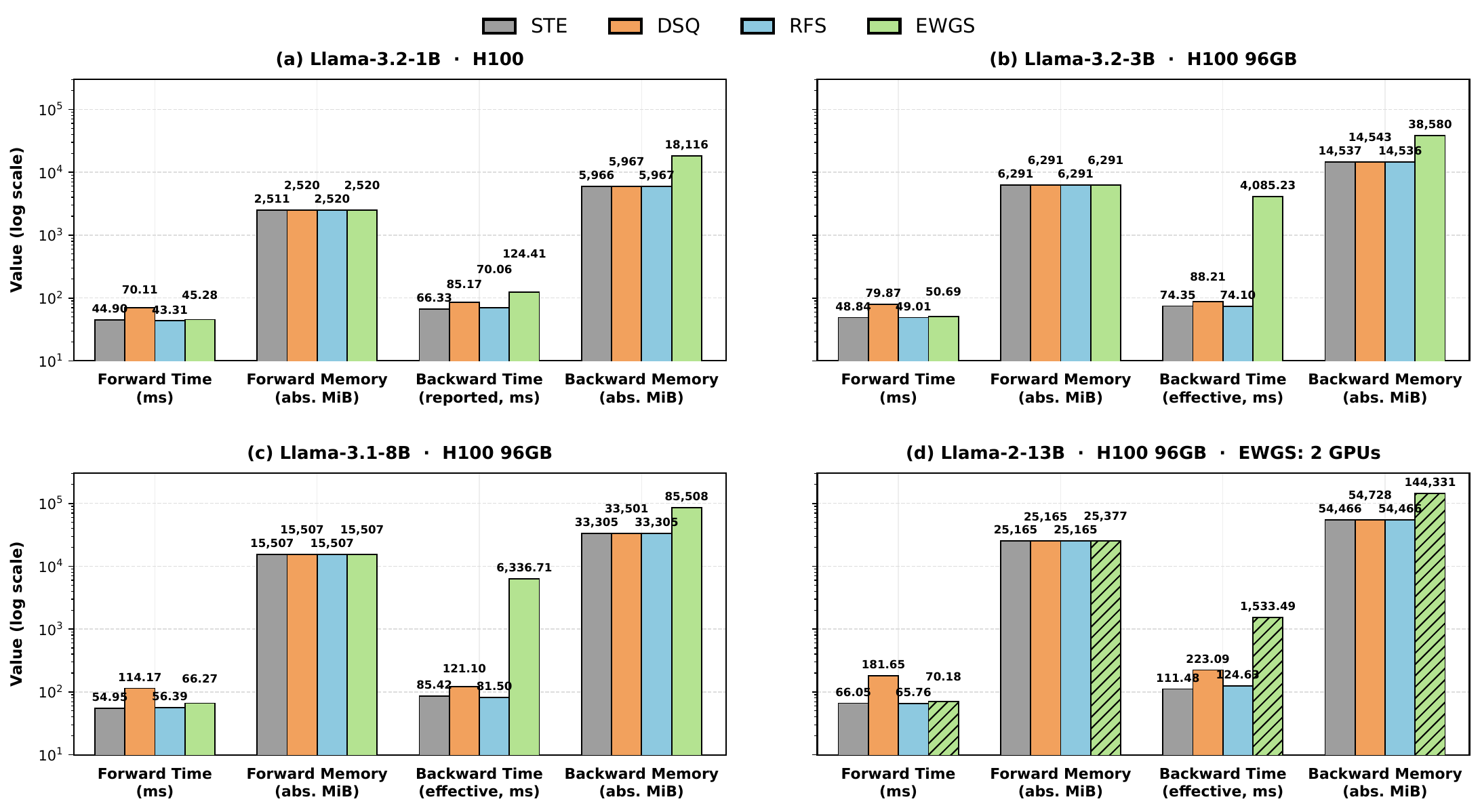}
    \caption{\vspace{-0.2em}Time and memory comparison on batch size as 4 and sequence length as 128 across 1B-13B LLMs. Lower is better.}
    \label{fig:time_space_complexity_comparison}
    \vspace{-0.8em}
\end{wrapfigure}
We benchmark \algacro{} against STE, DSQ, and EWGS on LLaMA-1B-13B with batch size 4 and sequence length 128. As shown in \autoref{fig:time_space_complexity_comparison}, \algacro{} nearly matches STE regarding forward and backward latency and peak memory. DSQ contains a multi-step gradient estimator, increasing both forward and backward cost. EWGS incurs substantial backward cost from Hessian approximation, resulting in about \textbf{$\bm{3\times}$ higher peak backward memory} than \algacro{} and STE. These costs can limit their use in modern large models. Consequently, \algacro{} provides a plug-and-play extension of STE with negligible computational overhead.

\newpage
\section{Experiments}\label{sec:exp}

We extensively evaluate \algacro{} across diverse quantization paradigms, including quantization-aware training (QAT), post-training quantization (PTQ), and quantization-aware distillation (QAD). Our experiments cover a broad range of architectures and applications, including large language models (LLMs), diffusion-based generative recommendation models, vision transformers (ViTs), and convolutional neural networks (CNNs), spanning multiple quantization formats and precision levels. Beyond downstream performance, we systematically investigate the optimization properties of \algacro{} through training stability analyses, computational efficiency comparisons, and ablation studies of key design choices. Together, these experiments provide a comprehensive assessment of the effectiveness, robustness, efficiency, and generalizability of \algacro{}.

\textbf{Experimental Setup.}
\algacro{} directly extends the STE and can be seamlessly integrated into existing quantization methods in a plug-and-play manner. For each setting, we adopt a strong state-of-the-art baseline and follow its original experimental implementation  or our faithful reproduction. We replace only the gradient estimator with \algacro{} while keeping all other components unchanged. This controlled setup isolates the contribution of \algacro{} and ensures a fair and thorough comparison.

\textbf{Amplitude Configuration.} Throughout this work, we adopt a constant amplitude $A$, while the optimal value may vary across models and applications. We start with $A=0.184$ as the default setting across experiments, and perform a grid search over well-condition region if needed. Although dynamically scheduling the amplitude may offer further improvements, we focus on constant-amplitude configurations and leave the investigation of adaptive amplitude schedules to future work.


\subsection{Controlled Validation of Noise Robustness and Fourier Order}
\label{sec:noise_robustness}

We construct a controlled quantized quadratic benchmark to isolate surrogate gradient behavior from model architecture, training data, and the choice of downstream task. With a known optimal quantized solution and explicitly injected gradient noise, this benchmark allows us to examine both robustness to stochastic perturbations and the effect of Fourier order. It underlies the noise robustness comparison in~\autoref{fig:noise_robustness} and the Fourier order study in Section~\ref{sec:fourier_order}. In particular, we consider
\begin{equation}
    \min_{\mathbf{x}\in\mathbb{R}^{d}}
    \mathcal{L}(\mathbf{x})
    = \frac{1}{2}
    (\texttt{round}(\mathbf{x})-\mathbf{x}^{\star})^{\top}
    \mathbf{H}
    (\texttt{round}(\mathbf{x})-\mathbf{x}^{\star}),
\end{equation}
where $\texttt{round}(\cdot)$ denotes element-wise rounding, $\mathbf{x}^{\star}\in\{-1,+1\}^{\{10^2,10^3,10^4\}}$ is the optimal quantized solution, and $\mathbf{H}\in\mathbb{R}^{d\times d}$ is positive definite, with heterogeneous curvature and coupling between variables. All variables are initialized within their optimal quantization bins. Gaussian noise $\mathcal{N}(0,\sigma^2)$ is added to the upstream gradient before applying different surrogates, evaluating recovery rate, quantized loss, and bin-switch rate. The numerical results have been discussed in Section~\ref{sec:fourier_order} and~\ref{sec:noise_robustness}.

\subsection{QAT on Continuous Pre-Training}\label{sec:exp_qat_cpt}

\begin{table*}[t]
\centering
\caption{\centering QAT on LLaMA-3.2-1B in continuous pre-training for weight-only INT quantization.}
\label{tab:llama3-1b}
\resizebox{\linewidth}{!}{
\begin{tabular}{llllccccccccccccccl}
\toprule
\rowcolor{gray!20}  Model & W/A & Method & Setting & Arc-e & Arc-c & Boolq & Hellaswag & Openbookqa & Piqa & SciQ   & Winogrande & Best of 5 Avg & $\Delta$ & Mean ± Std \\
\midrule
{LLaMA-3.2-1B} & 16/16 & Baseline & Baseline & 60.61 & 36.01 & 63.70 & 63.78 & 36.60 & 74.43 & 88.40 & 60.06 & 60.45 & -- & -- \\
\midrule
{LLaMA-3.2-1B}& 4/16 & ParetoQ~\citep{paretoq2025} & 20B Tokens \& lr=1e-4 & 65.49 & 36.86 & 63.82 & 61.22 & 39.40 & 74.70 & 86.70 & 59.51 & 60.96 & -- & 60.58 ± 0.36  \\
& 4/16 & DSQ~\citep{gong2019differentiable} & 20B Tokens \& lr=1e-4 & 65.45 & 37.37 & 63.73 & 62.04 & 39.40 & 74.16 & 86.40 & 59.98 & \underline{61.07} & -- & 59.93 ± 0.72 \\
& 4/16 & EWGS ($\delta=0.001$) & 20B Tokens \& lr=1e-4 & 65.53 & 37.32 & 64.10 & 61.18 & 39.40 & 74.52	& 86.40 & 59.98	& 61.05 & -- & 60.46 ± 0.52 \\
& \cellcolor{blue!10}4/16 & \cellcolor{blue!10}\textbf{\algacro{}-W} (A=0.21, upon ParetoQ) & \cellcolor{blue!10}20B Tokens \& lr=1e-4 & \cellcolor{blue!10}65.74 & \cellcolor{blue!10}37.54 & \cellcolor{blue!10}64.01 & \cellcolor{blue!10}61.15 & \cellcolor{blue!10}40.00 & \cellcolor{blue!10}74.59 & \cellcolor{blue!10}86.40 & \cellcolor{blue!10}60.46 & \cellcolor{blue!10}\textbf{61.24} & \cellcolor{blue!10}\textbf{\textcolor{green!60!black}{+0.25}} & \cellcolor{blue!10}\textbf{60.64 ± 0.35} \\
\midrule
{LLaMA-3.2-1B}& 3/16 & ParetoQ~\citep{paretoq2025} & 20B Tokens \& lr=2e-4 & 64.24 &35.69 &  61.23 & 58.91 & 37.40 & 73.32 & 87.50  & 58.27 & {59.57} & -- & 58.80 ± 0.63 \\
& 3/16 & DSQ~\citep{gong2019differentiable} & 20B Tokens \& lr=2e-4  &  60.77 & 32.85 & 59.76 & 56.21 & 36.60 & 72.42 & 83.10  & 57.62 & 57.42 & -- & 52.14 ± 10.71 \\
& 3/16 & EWGS ($\delta=0.001$) & 20B Tokens \& lr=2e-4  & 64.13 & 35.92 & 62.71 & 58.87 & 37.80 & 73.24 & 86.30 &	58.49 & \underline{59.68} & -- & 58.40 ± 1.12 \\
& \cellcolor{blue!10}3/16 & \cellcolor{blue!10}\textbf{\algacro{}-W} (A=0.21, upon ParetoQ) & 20B Tokens \& lr=2e-4 & \cellcolor{blue!10}64.06 & \cellcolor{blue!10}36.43  & \cellcolor{blue!10}63.24 & \cellcolor{blue!10}59.49 & \cellcolor{blue!10}37.80 & \cellcolor{blue!10}73.67 & \cellcolor{blue!10}86.7  & \cellcolor{blue!10}59.59 & \cellcolor{blue!10}\textbf{60.12} & \cellcolor{blue!10}\textbf{\textcolor{green!60!black}{+2.70}} & \cellcolor{blue!10}\textbf{59.93 ± 0.14}
\\
\midrule
{LLaMA-3.2-1B}& 2/16 & ParetoQ~\citep{paretoq2025} & 30B Tokens \& lr=1e-4 & 60.02 & 34.22 & 57.65 & 55.63 & 35.80 & 72.91 & 82.90 & 59.19 & \underline{57.29} & -- & 52.14 ± 10.71  \\
& 2/16 & DSQ~\citep{gong2019differentiable} & 30B Tokens \& lr=1e-4 & 59.13 & 32.59 & 58.72 & 55.65 & 36.20 & 72.03 & 80.50 & 56.27 & 56.39 & -- & 44.86 ± 13.67 \\
& 2/16 & EWGS ($\delta=0.001$) & 30B Tokens \& lr=1e-4 & 59.87 & 33.48 & 58.45 & 54.42 & 36.20 & 72.87 & 82.50 & 58.42 & 57.03 & -- & 50.95 ± 6.79 \\
& \cellcolor{blue!10}2/16 & \cellcolor{blue!10}\textbf{\algacro{}-W} (A=0.21, upon ParetoQ) & \cellcolor{blue!10}30B Tokens\& lr=1e-4  & \cellcolor{blue!10}61.53 & \cellcolor{blue!10}32.94 & \cellcolor{blue!10}63.00 & \cellcolor{blue!10}56.24 & \cellcolor{blue!10}37.40 & \cellcolor{blue!10}72.63 & \cellcolor{blue!10}83.10 & \cellcolor{blue!10}57.77 &  \cellcolor{blue!10}\textbf{58.08} & \cellcolor{blue!10}\textbf{\textcolor{green!60!black}{+1.69}} & \cellcolor{blue!10}\textbf{54.73 ± 5.48} \\
\midrule

{LLaMA-3.2-3B} & 16/16 & Baseline & Baseline  & 71.63 & 45.99 & 73.39 & 73.61 & 43.00 & 77.48 & 92.70 & 69.85 & 68.46 & -- & -- \\
\midrule
{LLaMA-3.2-3B} & 4/16 & ParetoQ~\citep{paretoq2025} & 20B Tokens \& lr=1e-4 & 71.83 & 45.48 & 70.13 & 71.20 & 42.40 & 76.58 & 90.60 & 66.25 & 66.81 & -- & 66.45 $\pm$ 0.42 \\
& 4/16 & DSQ~\citep{gong2019differentiable} & 20B Tokens \& lr=1e-4 & 70.19 & 41.73 & 68.39 & 64.58 & 39.40 & 76.51 & 90.90 & 64.40 & 64.48 & -- & 63.38 $\pm$ 0.69 \\
& 4/16 & EWGS ($\delta=0.001$) & 20B Tokens \& lr=1e-4 & 71.91 & 45.45 & 70.01 & 71.32 & 42.40 & 76.56 & 90.70 & 66.39 & \underline{66.84} & -- & 66.42 $\pm$ 0.48 \\
& \cellcolor{blue!10}4/16 & \cellcolor{blue!10}\textbf{\algacro{}-W} (A=0.21, upon ParetoQ) & \cellcolor{blue!10}20B Tokens \& lr=1e-4 & \cellcolor{blue!10}72.05 & \cellcolor{blue!10}44.97 & \cellcolor{blue!10}70.21 & \cellcolor{blue!10}71.28 & \cellcolor{blue!10}42.00 & \cellcolor{blue!10}77.58 & \cellcolor{blue!10}91.50 & \cellcolor{blue!10}67.64 & \cellcolor{blue!10}\textbf{67.15} & \cellcolor{blue!10}\textbf{\textcolor{green!60!black}{+2.67}} & \cellcolor{blue!10}\textbf{67.03 $\pm$ 0.13} \\
\midrule
{LLaMA-3.2-3B} & 3/16 & ParetoQ~\citep{paretoq2025} & 20B Tokens \& lr=1e-4 & 71.47 & 45.16 & 70.28 & 70.00 & 42.00 & 76.15 & 91.00 & 65.93 & \underline{66.50} & -- & 65.91 $\pm$ 0.56 \\
& 3/16 & DSQ~\citep{gong2019differentiable} & 20B Tokens \& lr=1e-4 & 66.58 & 41.64 & 70.24 & 66.58 & 40.60 & 76.28 & 89.80 & 64.48 & 64.52 & -- & 57.29 $\pm$ 13.61 \\
& 3/16 & EWGS ($\delta=0.001$) & 20B Tokens \& lr=1e-4 & 71.09 & 44.90 & 70.30 &  69.82 & 42.40 & 76.27 & 90.80 & 65.95 & 66.44 & -- & 65.68 $\pm$ 0.82\\
& \cellcolor{blue!10}3/16 & \cellcolor{blue!10}\textbf{\algacro{}-W} (A=0.21, upon ParetoQ) & \cellcolor{blue!10}20B Tokens \& lr=1e-4 & \cellcolor{blue!10}71.04 & \cellcolor{blue!10}44.97 & \cellcolor{blue!10}69.02 & \cellcolor{blue!10}70.81 & \cellcolor{blue!10}44.00 & \cellcolor{blue!10}78.29 & \cellcolor{blue!10}90.40 & \cellcolor{blue!10}66.69 & \cellcolor{blue!10}\textbf{66.90} & \cellcolor{blue!10}\textbf{\textcolor{green!60!black}{+2.38}} & \cellcolor{blue!10}\textbf{66.34 $\pm$ 0.44} \\
\midrule
{LLaMA-3.2-3B} & 2/16 & ParetoQ~\citep{paretoq2025} & 30B Tokens \& lr=1e-4 & 65.73 & 38.08 & 65.73 & 64.13 & 39.40 & 74.68 & 84.30 & 61.43 & 61.69 & -- & 56.09 $\pm$ 10.70 \\
& 2/16 & DSQ~\citep{gong2019differentiable} & 30B Tokens \& lr=1e-4 & 69.19 & 40.78 & 65.54 & 66.03 & 41.60 & 74.92 & 88.60 & 63.61 & \textbf{63.78} & -- & 50.91 $\pm$ 14.59 \\
& 2/16 & EWGS ($\delta=0.001$) & 30B Tokens \& lr=1e-4  & 65.77 & 38.18 & 65.80 & 63.98 & 40.00 & 74.72 & 85.10 & 61.89 & 61.93 & -- & 54.84 $\pm$ 13.45\\
& \cellcolor{blue!10}2/16 & \cellcolor{blue!10}\textbf{\algacro{}-W} (A=0.21, upon ParetoQ) & \cellcolor{blue!10}30B Tokens \& lr=1e-4 & \cellcolor{blue!10}68.83 & \cellcolor{blue!10}40.98 & \cellcolor{blue!10}65.81 & \cellcolor{blue!10}65.58 & \cellcolor{blue!10}41.00 & \cellcolor{blue!10}75.13 & \cellcolor{blue!10}88.20 & \cellcolor{blue!10}63.10 & \cellcolor{blue!10}\underline{63.57} & \cellcolor{blue!10}-0.21 & \cellcolor{blue!10}\textbf{59.39 $\pm$ 8.06} \\
\bottomrule
\end{tabular}
}
\end{table*}

We evaluate \algacro{} in the continuous pre-training setting by performing low-bit QAT on LLMs over large-scale pre-training corpora. Following ParetoQ~\citep{paretoq2025}, we conduct weight-only integer QAT on LLaMA-3.2-1B and LLaMA-3.2-3B~\citep{grattafiori2024llama3herdmodels} under 2--4 bits. We compare against representative surrogate paradigms: ParetoQ~, a state-of-the-art STE-based QAT method, DSQ~\citep{gong2019differentiable}, a canonical multi-step soft-rounding approach, and EWGS~\citep{lee2021network} with gradient scaling mechanism. We adopt EWGS's fixed-scaling variant with $\delta=0.001$, following the recommendation in its official repository, as the Hessian-based scaling estimation incurs excessive memory overhead and results in out-of-memory errors in the experimental setting (see Section~\ref{sec:efficiency_comparison}). The training corpus mixes SlimPajama~\citep{cerebras2023slimpajama} and FineWeb-Edu~\citep{penedo2024finewebdatasetsdecantingweb} at a 1:1 ratio, with the token budget and learning rate varied across quantization settings. This comparison assesses whether a faithful surrogate can improve low-bit quantization beyond STE and existing alternatives.

\textbf{Results on LLaMA-3.2-1B.}
As shown in \autoref{tab:llama3-1b}, RFS consistently achieves strong performance while substantially improving training stability across runs. At 4-bit, RFS achieves 61.24 and a mean of $60.64\pm0.35$, outperforming both ParetoQ and DSQ. The advantage becomes more pronounced at lower precision. At 3-bit, RFS achieves $59.93\pm0.14$, compared with $58.80\pm0.63$ for ParetoQ and $52.14\pm10.71$ for DSQ, while also attaining the highest Best-of-$5$ result of 60.12. The large variance of DSQ is due to the occurrence of training collapse. At 2-bit, where optimization becomes substantially more challenging, RFS remains considerably more stable than DSQ ($54.73\pm5.48$ vs.\ $44.86\pm13.67$). These results show that RFS not only improves peak performance, but reduces variance and mitigates training collapse under aggressive quantization.

\textbf{Results on LLaMA-3.2-3B.}
Similar trends are observed on the larger LLaMA-3.2-3B model.
At \textbf{4-bit} and \textbf{3-bit}, \algacro{} achieves the best Best-of-$N$ performance while also attaining the highest multi-seed mean with low variance, reaching $67.03\pm0.13$ and $66.34\pm0.44$, respectively.
The stability advantage becomes more pronounced at {2-bit}: ParetoQ and DSQ exhibit large run-to-run variance ($10.70$ and $14.59$), indicating frequent training collapse, whereas \algacro{} achieves a substantially higher mean of $59.39$ with a lower standard deviation of $8.06$.
Notably, although DSQ obtains a slightly higher 2-bit Best-of-$N$ result (63.78 vs.\ 63.57), its mean drops to only 50.91, highlighting its sensitivity to individual runs.
Overall, \algacro{} provides both strong peak performance and substantially more robust optimization, with its stability advantage becoming increasingly evident under aggressive quantization.

\newpage
\subsection{QAT on Post-Training Reasoning}\label{sec:exp_qat_ptr}

\begin{wraptable}{r}{0.48\textwidth}
\centering
\vspace{-1em}
\caption{Full NVFP4 W4A4KV4 upon ReQAT~\citep{lee2026reqat} on DeepSeek-R1-14B.}
\label{tab:reqat_nvfp4}
\resizebox{\linewidth}{!}{
\begin{tabular}{@{}llccc@{}}
\toprule
\rowcolor{gray!20} \textbf{Dataset} & \textbf{Surrogate}
& \textbf{Correct} & \textbf{Best-of-3 Acc. (\%)} & \textbf{$\Delta$} \\
\midrule
& STE     & 17 / 30   & 56.67          & -- \\
 AIME-2025 & \cellcolor{blue!5}\textbf{\algacro{}-W}   & \cellcolor{blue!5} 19 / 30   & \cellcolor{blue!5} 63.33    & \cellcolor{blue!5}\textbf{\textcolor{green!60!black}{6.66$\uparrow$}} \\
&  \cellcolor{blue!10}\textbf{\algacro{}-W + \algacro{}-Act} & \cellcolor{blue!10} 20 / 30   & \cellcolor{blue!10} \textbf{66.67} & \cellcolor{blue!10} \textbf{\textcolor{green!60!black}{10.00$\uparrow$}} \\
\midrule
& STE     & 54 / 90   & 60.00         & -- \\
AIME-90 &  \cellcolor{blue!5}\textbf{\algacro{}-W}   & \cellcolor{blue!5}  56 / 90   & \cellcolor{blue!5}  62.22  & \cellcolor{blue!5} \textbf{\textcolor{green!60!black}{2.22$\uparrow$}} \\
&  \cellcolor{blue!10}\textbf{\algacro{}-W + \algacro{}-Act} & \cellcolor{blue!10} 57 / 90   & \cellcolor{blue!10} \textbf{63.33} & \cellcolor{blue!10} \textbf{\textcolor{green!60!black}{3.33$\uparrow$}} \\
\midrule
& STE     & 470 / 500 & 94.00          & -- \\
 MATH-500 &  \cellcolor{blue!5}\textbf{\algacro{}-W}   & \cellcolor{blue!5} 479 / 500 & \cellcolor{blue!5} 95.80   & \cellcolor{blue!5} \textbf{\textcolor{green!60!black}{1.80$\uparrow$}} \\
& \cellcolor{blue!10}\textbf{\algacro{}-W + \algacro{}-Act} & \cellcolor{blue!10}  481 / 500 & \cellcolor{blue!10} \textbf{96.20} & \cellcolor{blue!10} \textbf{\textcolor{green!60!black}{2.20$\uparrow$}} \\
\bottomrule
\end{tabular}
}
\end{wraptable}
We further evaluate \algacro{} on post-training reasoning using ReQAT~\citep{lee2026reqat}, a recent QAT framework designed for low-precision reasoning models. Following its full-quantization setting, we adopt NVFP4 W4A4KV4 quantization on DeepSeek-R1-14B~\citep{guo2025deepseek} and replace STE with \algacro{}, while keeping the remaining ReQAT training recipe unchanged. We evaluate mathematical reasoning  accuracy on AIME-2025~\citep{zhang2025american}, AIME-90, and MATH-500~\citep{lightman2024let}, and report the mean over three training seeds. As shown in~\autoref{tab:reqat_nvfp4}, \algacro{} consistently improves upon the STE baseline across all three benchmarks, with gains from  \textcolor{ForestGreen}{\textbf{1.80\%}} to \textcolor{ForestGreen}{\textbf{10.00\%}}, demonstrating its effectiveness for aggressive NVFP4 quantization in reasoning-intensive post-training.

\subsection{QAT on Generative Recommendation}\label{sec:exp_qat_generative_recommendation}

\begin{wraptable}{r}{0.48\textwidth}
\centering
\caption{Diffusion-GR2's re-ranking best-of-3 accuracy on Amazon Beauty with Qwen3-8B-DLM as backbone under MXFP8 and MXFP4.}
\label{tab:diffusion_gr2_amazon_beauty}
\vspace{-1em}
\resizebox{\linewidth}{!}{
\begin{tabular}{llccc}
\toprule
\rowcolor{gray!20} \textbf{Precision} & \textbf{Surrogate}
& \textbf{R@1} & \textbf{R@3} & \textbf{NDCG@3} \\
\midrule
BF16         & --          & 0.2768 & 0.5548 & 0.4358 \\
\midrule
W8A8 MXFP8   & STE         & 0.2760 & 0.5531 & 0.4343 \\
& \cellcolor{blue!5}\textbf{\algacro{}-W}  & \cellcolor{blue!5}0.2764 & \cellcolor{blue!5}0.5544 & \cellcolor{blue!5}0.4351 \\
& \cellcolor{blue!10}\textbf{\algacro{}-W + \algacro{}-Act}  & \cellcolor{blue!10}\textbf{0.2769} & \cellcolor{blue!10}\textbf{0.5550} & \cellcolor{blue!10}\textbf{0.4362} \\
\midrule
W4A4 MXFP4   & STE         & 0.2731 & 0.5520 & 0.4339 \\
& \cellcolor{blue!5}\textbf{\algacro{}-W}  & \cellcolor{blue!5}0.2756 & \cellcolor{blue!5}0.5542 & \cellcolor{blue!5}0.4350 \\
& \cellcolor{blue!10}\textbf{\algacro{}-W + \algacro{}-Act}  & \cellcolor{blue!10}\textbf{0.2764} & \cellcolor{blue!10}\textbf{0.5547} & \cellcolor{blue!10}\textbf{0.4352} \\
\bottomrule
\end{tabular}
}
\vspace{-1em}
\end{wraptable}
We adopt Diffusion-GR2~\citep{li2026gr2,zhang2026diffusion}, a representative generative recommendation framework for the reranking tasks, and perform QAT under both W8A8 MXFP8 and W4A4 MXFP4 quantization. The backbone is a Qwen3-8B diffusion language model~\citep{li2025survey}, with training and evaluation conducted on the Amazon Beauty dataset~\citep{mcauley2015image}. As shown in~\autoref{tab:diffusion_gr2_amazon_beauty}, \algacro{} consistently outperforms STE across both MXFP8 and MXFP4 settings, yielding clear improvements in ranking quality under different quantization precisions. These results demonstrate that the improved surrogate gradient of \algacro{} transfers effectively to large-scale generative recommendation and remains robust under aggressive low-precision quantization. These results highlight the practical potential of \algacro{} for efficient generative recommendation system.

\subsection{QAT on Binary Neural Network}

\begin{wraptable}{r}{0.48\textwidth}
\centering
\vspace{-1.1em}
\caption{\centering BNN on ResNet-20 over CIFAR-10.}
\label{tab:resnet20_cifar10}
\vspace{-0.5em}
\resizebox{\linewidth}{!}{
\begin{tabular}{lccc}
\toprule
\rowcolor{gray!20} \textbf{Method}   & \textbf{W/A}
& \textbf{Best-of-3 Acc.} & \textbf{Mean $\pm$ std Acc.}  \\
\midrule
FP32  & 32/32   & 92.10 & -- \\
\midrule
DoReFa-Net~\citep{zhou2016dorefa}  & 1/1    & 84.44 & -- \\
XNOR-Net~\citep{rastegari2016xnor}   & 1/1   & 85.23 & -- \\
LNS~\citep{han2020training}  & 1/1    & 85.78 & -- \\
TBN~\citep{wan2018tbn}  & 1/2   & 84.34 & -- \\
DSQ~\citep{gong2019differentiable}  & 1/1    & 84.11 & -- \\
IR-Net~\citep{qin2020forward}  & 1/1    & 85.40 & -- \\
FDA-BNN~\citep{xu2021learning}\dagger  & 1/1  & 85.86 & -- \\
\midrule
\rowcolor{blue!5} \textbf{\algacro{}-W + STE-Act} (A=0.05)\ddagger & 1/1   & {85.22} & {$85.02 \pm 0.23$}\\
\rowcolor{blue!5} \textbf{STE-W + \algacro{}-Act}  (A=0.05)\ddagger & 1/1   & {85.51} & {$85.34 \pm 0.22$}\\
\rowcolor{blue!5} \textbf{\algacro{}-W + \algacro{}-Act} (A=0.05)\ddagger & 1/1  & \textbf{86.14} & $\mathbf{85.78 \pm 0.32}$ \\
\bottomrule
\multicolumn{4}{l}{$^\dagger$ Our reproduction since the original training code is not publicly available. }\\
\multicolumn{4}{l}{$^\ddagger$ FDA-BNN and~\algacro{} use the same training setup.}
\end{tabular}
}
\vspace{-1em}
\end{wraptable}
We apply~\algacro{} to a binary neural network (BNN) with 1-bit weights and activations. Following FDA-BNN~\citep{xu2021learning}, we conducted comparison over ResNet-20 on CIFAR-10 and SGD for optimization. As shown in~\autoref{tab:resnet20_cifar10}, applying~\algacro{} jointly to weights and activations with $A=0.05$ achieves $85.78 \pm 0.32\%$ mean accuracy over three runs, exceeding the weight-only and activation-only configurations by $0.76\%$ and $0.44\%$, respectively. Activation-only \algacro{} outperforms weight-only \algacro{}, suggesting that activation structure is more effective in BNN.
The joint configuration achieves a best-of-3 accuracy of \textcolor{ForestGreen}{\textbf{86.14\%}} higher than the FDA-BNN reproduction by \textcolor{ForestGreen}{\textbf{0.28\%}}. This result demonstrates that the rotated Fourier surrogate with damped amplitude offers a simple and efficient formulation while achieving better performance than a direct Fourier construction. The latter requires additional modules to tune extra hyperparameters and limits the generalization to broader quantization setups.

\subsection{QAT on Image Classification}

\begin{wraptable}{r}{0.55\textwidth}
\centering
\small
\vspace{-1em}
\caption{\centering QAT ImageNet top-1 Acc (\%) for ResNet-18/34.}
\label{tab:ewgs_resnet_imagenet}
\vspace{-0.5em}
\resizebox{\linewidth}{!}{%
\begin{tabular}{llcccc}
\toprule
\rowcolor{gray!20} Model & Method & FP32 & W4A4 & W3A3 & W2A2 \\
\midrule
 & PACT~\citep{choi2018pact}   & 70.2 & 69.2 & 68.1 & 64.4 \\
 & LQ-Net~\citep{zhang2018lq} & 70.3 & 69.3 & 68.2  & 64.9 \\
 & QIL~\citep{jung2019learning}    & 70.2 & 70.1  & 69.2  & 65.7 \\
 & DSQ~\citep{gong2019differentiable}    & 69.9 & 69.6 & 68.7 & 65.2 \\
ResNet18 & LSQ~\citep{esser2019learned}    & 70.1 & 70.7 & 69.4 & 66.7 \\
 & LSQ+~\citep{bhalgat2020lsqplus}   & 70.1 & 70.8 & 69.3 & 66.8 \\
 & {EWGS}~\citep{lee2021network} & 69.9 & 70.6 & 69.7 & 67.0 \\
& \cellcolor{blue!10}\textbf{\algacro{}-W} (A=0.05) + Act-STE  & \cellcolor{blue!10}69.9 & \cellcolor{blue!10}70.6 & \cellcolor{blue!10}69.6 & \cellcolor{blue!10}66.9 \\
& \cellcolor{blue!10}\textbf{\algacro{}-W (A=0.05) + \algacro{}-Act (A=0.01)}$^{\ddagger}$ & \cellcolor{blue!10}69.9 & \cellcolor{blue!10}\textbf{70.7}  & \cellcolor{blue!10}69.7 & \cellcolor{blue!10}67.0 \\
\midrule
&  LSQ~\citep{esser2019learned} & 74.1 &  74.1 & 73.4 & 71.6  \\
& ABC-Net~\citep{lin2017towards} & 73.3 &  -- & 66.7 & -- \\
& LQ-Net~\citep{zhang2018lq}  & 73.8 & -- & 71.9 & 69.8  \\
ResNet34 & QIL~\citep{jung2019learning}      & 73.7 & 73.7  & 73.1  & 70.6  \\
& DSQ~\citep{gong2019differentiable}      & 73.3 & 72.8 & 72.5 & 70.0 \\
& {EWGS}~\citep{lee2021network} & 73.3 & 73.9  & 73.3 & 71.4  \\
& \cellcolor{blue!10}\textbf{\algacro{}-W}$^{\ddagger}$  (A=0.05) + Act-STE  & \cellcolor{blue!10}73.3 & \cellcolor{blue!10}73.9 & \cellcolor{blue!10}73.3 & \cellcolor{blue!10}71.4 \\
& \cellcolor{blue!10}\textbf{\algacro{}-W}$^{\ddagger}$ (A=0.05) + \textbf{\algacro{}-Act} (A=0.01) & \cellcolor{blue!10}73.3   & \cellcolor{blue!10}\textbf{74.0} & \cellcolor{blue!10}73.3 & \cellcolor{blue!10}71.4\\
\bottomrule
\end{tabular}
}
\end{wraptable}
\autoref{tab:ewgs_resnet_imagenet} compares \algacro{} with EWGS and other QAT methods on ImageNet using ResNet-18 and ResNet-34, which have been well exploited in the past years. On ResNet-18, weight-only \algacro{} with an amplitude of 0.05 achieves top-1 accuracies of 70.6\%, 69.6\%, and 66.9\% at W4A4, W3A3, and W2A2, respectively, matching EWGS at 4 bits and remaining within 0.1\% at lower precisions. Adding activation \algacro{} with an amplitude of 0.01 increases these accuracies to 70.7\%, 69.7\%, and 67.0\%, slightly exceeding EWGS at W4A4 and matching it at W3A3 and W2A2. On ResNet-34, similar observation holds. Overall, for ResNet on Imagenet, the training pipeline has been exploited and standardized with limited headroom. EWGS and \algacro{} could perform competitively under appropriate hyper-parameter, where \algacro{} achieves a slightly better result on W4A4 setups.

\subsection{PTQ on Large Language Model}

\begin{table}[t]
\centering
\caption{\centering Post-Training-Quantization (PTQ) for LLaMA-2-7B and LLaMA-3-8B at W4A4KV16. }
\label{tab:local_quant_tasks}
\vspace{-0.8em}
\resizebox{\textwidth}{!}{%
\begin{tabular}{llcccccccccc}
\toprule
\rowcolor{gray!20} \textbf{Model} & \textbf{Method} & \textbf{WikiText-2 PPL} & \textbf{ARC-E} & \textbf{ARC-C} & \textbf{HellaSwag} & \textbf{PIQA} & \textbf{OBQA} & \textbf{SciQ} & \textbf{WinoGrande} & \textbf{Avg.} & \textbf{$\Delta$} \\
\midrule
\textbf{LLaMA-2-7B} & BF16 & 5.4708 & 74.07 & 45.56 & 75.99 & 78.84 & 44.20 & 91.40 & 69.46 & 68.50 & -- \\
 &  SpinQuant & 5.9323 & 70.16 & 42.58 & \textbf{73.60} & \textbf{77.10} & \textbf{42.60} & 91.30 & 66.61 & 66.28 & -- \\
 &  \cellcolor{blue!10}\textbf{SpinQuant + \algacro{}-Act} (A=0.07) &  \cellcolor{blue!10}\textbf{5.6895} &  \cellcolor{blue!10}\textbf{70.37} &  \cellcolor{blue!10}\textbf{43.43} &  \cellcolor{blue!10}73.53 &  \cellcolor{blue!10}76.44 &  \cellcolor{blue!10}41.40 &  \cellcolor{blue!10}\textbf{91.80} &  \cellcolor{blue!10}\textbf{67.25} &  \cellcolor{blue!10}\textbf{66.32} &  \cellcolor{blue!10}\textbf{\textcolor{green!60!black}{0.04$\uparrow$}} \\
\cmidrule{2-12}
 & FlatQuant (RTN) & 5.7601 & 70.16 & 42.66 & \textbf{74.45} & \textbf{77.97} & 42.00 & 90.80 & \textbf{69.06} & 66.73 & -- \\
 &  \cellcolor{blue!10}\textbf{FlatQuant (RTN) + \algacro{}-Act}  & \cellcolor{blue!10}\textbf{5.7560} & \cellcolor{blue!10}\textbf{72.52} & \cellcolor{blue!10}\textbf{43.43} & \cellcolor{blue!10}74.24 & \cellcolor{blue!10}77.91 & \cellcolor{blue!10}\textbf{43.20} & \cellcolor{blue!10}\textbf{91.70} & \cellcolor{blue!10}68.04 & \cellcolor{blue!10}\textbf{67.29} & \cellcolor{blue!10}\textbf{\textcolor{green!60!black}{0.56$\uparrow$}}  \\
\cmidrule{2-12}
 & FlatQuant (GPTQ) & 5.7500 & 71.09 & 43.09 & 73.80 & 77.26 & 42.20 & 90.50 & \textbf{68.43} & 66.62 & -- \\
& \cellcolor{blue!10}\textbf{FlatQuant (GPTQ) + \algacro{}-Act} & \cellcolor{blue!10}\textbf{5.7390} & \cellcolor{blue!10}\textbf{71.38} & \cellcolor{blue!10}\textbf{43.26} & \cellcolor{blue!10}\textbf{74.22} & \cellcolor{blue!10}\textbf{78.24} & \cellcolor{blue!10}\textbf{43.80} & \cellcolor{blue!10}\textbf{91.70} & \cellcolor{blue!10}68.27 & \cellcolor{blue!10}\textbf{67.27} & \cellcolor{blue!10}\textbf{\textcolor{green!60!black}{0.65$\uparrow$}} \\
\midrule
\textbf{LLaMA-3-8B}  & BF16 & 6.1379 & 77.82 & 53.33 & 79.10 & 80.79 & 45.00 & 93.90 & 72.93 & 71.84 & --\\
 & SpinQuant & 7.3222 & 75.72 & 48.29 & 75.68 & 78.18 & 42.20 & 92.80 & \textbf{70.09} & 68.99 & -- \\
&  \cellcolor{blue!10}\textbf{SpinQuant + \algacro{}-Act} (A=0.05) &  \cellcolor{blue!10}\textbf{7.0723} & \cellcolor{blue!10}\textbf{77.27} & \cellcolor{blue!10}\textbf{48.89} & \cellcolor{blue!10}\textbf{76.88} & \cellcolor{blue!10}\textbf{78.40} & \cellcolor{blue!10}\textbf{43.20} & \cellcolor{blue!10}\textbf{93.10} & \cellcolor{blue!10}69.22 & \cellcolor{blue!10}\textbf{69.57} & \cellcolor{blue!10}\textbf{\textcolor{green!60!black}{0.58$\uparrow$}} \\
\cmidrule{2-12}
& FlatQuant (RTN) & 6.9077 & 75.00 & 48.72 & 76.84 & 79.11 & \textbf{43.20} & \textbf{93.20} & 70.80 & 69.55 \\
& \cellcolor{blue!10}\textbf{FlatQuant (RTN) + \algacro{}-Act} & \cellcolor{blue!10}\textbf{6.8975} & \cellcolor{blue!10}\textbf{75.17} & \cellcolor{blue!10}\textbf{49.49} & \cellcolor{blue!10}\textbf{77.15} & \cellcolor{blue!10}\textbf{79.16} & \cellcolor{blue!10}42.00 & \cellcolor{blue!10}\textbf{93.20} & \cellcolor{blue!10}\textbf{72.53} & \cellcolor{blue!10}\textbf{69.81} &  \cellcolor{blue!10}\textbf{\textcolor{green!60!black}{0.26$\uparrow$}} \\
\cmidrule{2-12}
 & FlatQuant (GPTQ) & 6.8344 & 73.44 & 48.29 & \textbf{76.95} & 79.82 & \textbf{43.80} & 93.50 & \textbf{71.19} & 69.57 & -- \\
&  \cellcolor{blue!10}\textbf{FlatQuant (GPTQ) + \algacro{}-Act} & \cellcolor{blue!10}\textbf{6.8232} & \cellcolor{blue!10}\textbf{77.15} & \cellcolor{blue!10}\textbf{50.17} & \cellcolor{blue!10}76.86 & \cellcolor{blue!10}\textbf{80.03} & \cellcolor{blue!10}43.20 & \cellcolor{blue!10}\textbf{94.10} & \cellcolor{blue!10}\textbf{71.19} & \cellcolor{blue!10}\textbf{70.39} & \cellcolor{blue!10}\textbf{\textcolor{green!60!black}{0.82$\uparrow$}} \\
\bottomrule
\end{tabular}
}
\end{table}

We evaluate~\algacro{} in post-training quantization (PTQ) of LLaMA-2-7B and LLaMA-3-8B under the W4A4KV16 setting by replacing the STE in the activation module upon SpinQuant~\citep{liu2024spinquant} and FlatQuant~\citep{sun2024flatquant}. \autoref{tab:local_quant_tasks} reports WikiText-2 perplexity and accuracy on common-sense reasoning benchmarks. Activation \algacro{} improves overall downstream accuracy and perplexity in all evaluated configurations. For FlatQuant, it increases average accuracy by \textcolor{ForestGreen}{\textbf{0.65\%}} on LLaMA-2-7B, and by \textcolor{ForestGreen}{\textbf{0.82\%}} on LLaMA-3-8B. For SpinQuant, \algacro{} reduces WikiText-2 perplexity from 5.9323 to 5.6895 on LLaMA-2-7B and from 7.3222 to 7.0723 on LLaMA-3-8B, while improving average accuracy by \textcolor{ForestGreen}{\textbf{0.04\%}} and \textcolor{ForestGreen}{\textbf{0.57\%}}, respectively.

\subsection{PTQ on Image Classification}\label{sec:exp_ptq_img_classification}

\begin{wraptable}{r}{0.5\textwidth}
\centering
\vspace{-1em}
\caption{\centering Post-Training-Quantization (PTQ) on ImageNet with CNNs (ResNet-18 and MobileNetV2).}
\vspace{-0.5em}
\label{tab:rdfs_imagenet}
\resizebox{\linewidth}{!}{
\begin{tabular}{lccc}
\toprule
\rowcolor{gray!20} Method & W/A & ResNet-18 & MobileNetV2 \\
\midrule
Full Precision & 32/32 & 71.06 & 72.49 \\
\midrule
ACIQ-Mix~\citep{banner2018aciq} & 4/4 & 67.00 & -- \\
ZeroQ~\citep{cai2020zeroq} & 4/4 & 21.71 & 26.24 \\
LAPQ~\citep{nahshan2021loss} & 4/4 & 60.30 & 49.70 \\
AdaQuant~\citep{hubara2020improving} & 4/4 & 69.60 & 47.16 \\
Bit-Split~\citep{wang2020towards} & 4/4 & 67.56 & -- \\
AdaRound~\citep{nagel2020up} & 4/4 & 67.96 & 61.52 \\
BRECQ~\citep{li2021brecq} & 4/4 & 69.60 & 66.57 \\
QDROP~\citep{wei2022qdrop} & 4/4 & 69.62 & 68.84 \\
NICE~\citep{baskin2021nice} & 4/4 &  69.79 & -- \\
NWQ~\citep{zheng2022leveraging} & 4/4 & $69.85$ & $69.14$ \\
\rowcolor{blue!10} \textbf{NWQ + \algacro{}-Act} & 4/4 & \textbf{69.99} & \textbf{69.43} \\
\midrule
AdaQuant~\cite{hubara2020improving} & 3/3 & 60.09 & 2.23 \\
AdaRound~\citep{nagel2020up} & 3/3 & 64.66 & 15.20 \\
BRECQ~\citep{li2021brecq} & 3/3 & 65.87 & 23.41 \\
QDROP~\citep{wei2022qdrop} & 3/3 & 66.75 & 57.98 \\
NICE~\citep{baskin2021nice} & 3/3 &  67.68 & -- \\
NWQ~\citep{zheng2022leveraging} & 3/3 & $67.58$ & $61.24$ \\
\rowcolor{blue!10} \textbf{NWQ + \algacro{}-Act} & 3/3 & \textbf{68.38} & \textbf{63.02} \\
\bottomrule
\end{tabular}
}
\end{wraptable}
We evaluate \algacro{} for PTQ on ImageNet-1K~\citep{deng2009imagenet} across CNNs and vision transformers (ViTs), applying Act-\algacro{} to NWQ~\citep{zheng2022leveraging} for ResNet-18 and MobileNetV2, and FIMA-Q~\citep{wu2025fima} and LS-ViT~\citep{hwang2026ls} for DeiT and Swin. For CNNs, we report the best Top-1 accuracy over three independent runs. As shown in~\autoref{tab:rdfs_imagenet}, Act-\algacro{} improves NWQ across both architectures and bit-widths, with W3A3 gains of 0.80\% on ResNet-18 and 1.78\% on MobileNetV2, versus 0.14\% and 0.29\% under W4A4. For ViTs, \autoref{tab:fima_ls_vit}  shows improvements over FIMA-Q and LS-ViT in the reported configurations, with larger gains under W3A3. On DeiT-S, Act-\algacro{} improves FIMA-Q from 69.13\% to 69.85\% and LS-ViT from 69.41\% to 70.10\%, yielding gains of 0.72\% and 0.69\%, respectively. The corresponding gains on Swin-S are 0.53\% and 0.76\%.

\begin{table}[h]
\centering
\scriptsize
\caption{\centering PTQ ImageNet Top-1 accuracy (\%) of FIMA-Q and LS-ViT with \algacro{} on DeiT and Swin.}
\label{tab:fima_ls_vit}
\resizebox{0.85\linewidth}{!}{%
\begin{tabular}{llllll}
\toprule
\rowcolor{gray!20} \textbf{Method} & \textbf{W/A} & \textbf{DeiT-T} & \textbf{DeiT-S} & \textbf{DeiT-B} & \textbf{Swin-S}  \\
\midrule
Full precision & 32/32 & 72.71 & 79.85 & 81.80 & 83.23  \\
\midrule
FIMA-Q       & 4/4 & 66.84  & 76.87  & 80.33  & 81.82    \\
\rowcolor{blue!10}\textbf{FIMA-Q + Act-\algacro{}} & 4/4 & \textbf{66.98} & \textbf{76.88} & \textbf{80.35} & 81.82  \\
FIMA-Q       & 3/3 & 55.55  & 69.13  & 76.54  & 77.26    \\
\rowcolor{blue!10}\textbf{FIMA-Q + Act-\algacro{}} & 3/3 & \textbf{55.62} (A=0.1) & \textbf{69.85} & \textbf{76.59} (A=0.1) & \textbf{77.79}  \\
\midrule
LS-ViT & 4/4 & 67.05  & 76.89  & 80.41  & 81.82  \\
\rowcolor{blue!10}\textbf{LS-ViT + Act-\algacro{}} & 4/4 & \textbf{67.10} & \textbf{76.98} (A=0.15) & \textbf{80.43} (A=0.17) & \textbf{81.86} (A=0.21) \\
LS-ViT & 3/3 & 55.72  & 69.41  & 76.57  & 77.39  \\
\rowcolor{blue!10}\textbf{LS-ViT + Act-\algacro{}} & 3/3 & \textbf{55.95} (A=0.1) & \textbf{70.10} & \textbf{76.74} (A=0.15) & \textbf{78.15}  \\
\bottomrule
\end{tabular}
}
\end{table}

\subsection{Quantization-Aware Distillation}
\label{sec:exp_qad}

\begin{wraptable}{r}{0.43\linewidth}
\vspace{-1.2em}
\centering
\caption{WikiText-2 perplexity of BitDistiller on LLaMA-2-7B under W2A16 INT QAD.}
\label{tab:ppl_qad}
\vspace{-1em}
\scriptsize
\resizebox{\linewidth}{!}{
\begin{tabular}{@{}c c c c l c c@{}}
\toprule
\rowcolor{gray!10}\textbf{Bits} & \textbf{Ep.} & \textbf{Groups-of} & \textbf{Data}
& \textbf{Grad.} & \textbf{Tok.} & \textbf{PPL}$\downarrow$ \\
\midrule
\multirow{2}{*}{2}
& \multirow{2}{*}{8}
& \multirow{2}{*}{128}
& \multirow{2}{*}{8K}
& STE        & 38M  & 7.561\tiny{$\pm$.021} \\
& & & & \cellcolor{blue!10}\textbf{\algacro{}} & \cellcolor{blue!10}38M  & \cellcolor{blue!10}\textbf{7.545\tiny{$\pm$.007}} \\
\midrule
\multirow{2}{*}{2}
& \multirow{2}{*}{32}
& \multirow{2}{*}{128}
& \multirow{2}{*}{8K}
& STE        & 150M & 7.406\tiny{$\pm$.022} \\
& & & & \cellcolor{blue!10}\textbf{\algacro{}} & \cellcolor{blue!10}150M & \cellcolor{blue!10}\textbf{7.363\tiny{$\pm$.006}} \\
\bottomrule
\end{tabular}
}
\vspace{-0.8em}
\end{wraptable}
We also evaluate \algacro{} on quantization-aware distillation (QAD) using
BitDistiller~\citep{du2024bitdistiller} with LLaMA-2-7B~\citep{touvron2023llama}.
BitDistiller combines AWQ initialization~\citep{lin2024awq} with confidence-aware
self-distillation for low-bit LLM quantization. We directly replace STE with
\algacro{} for gradient estimation through rounding. We follow the default BitDistiller recipe with an effective batch size of 128,
learning rate $8\times10^{-6}$, and sequence length 1024 on Wikipedia and
Alpaca data. As shown in \autoref{tab:ppl_qad}, \algacro{} consistently improves
both perplexity and training stability over STE, reducing PPL from
7.561 to 7.545 with 38M tokens and from 7.406 to 7.363 with 150M tokens.
This demonstrates that \algacro{} remains effective when combined with
quantization-aware distillation.

\subsection{Training Stability Validation and Ablations}

\begin{wrapfigure}{r}{0.55\linewidth}
    \centering
    \vspace{-1.2em}
    \begin{subfigure}[t]{\linewidth}
        \centering
        \includegraphics[width=0.49\linewidth]{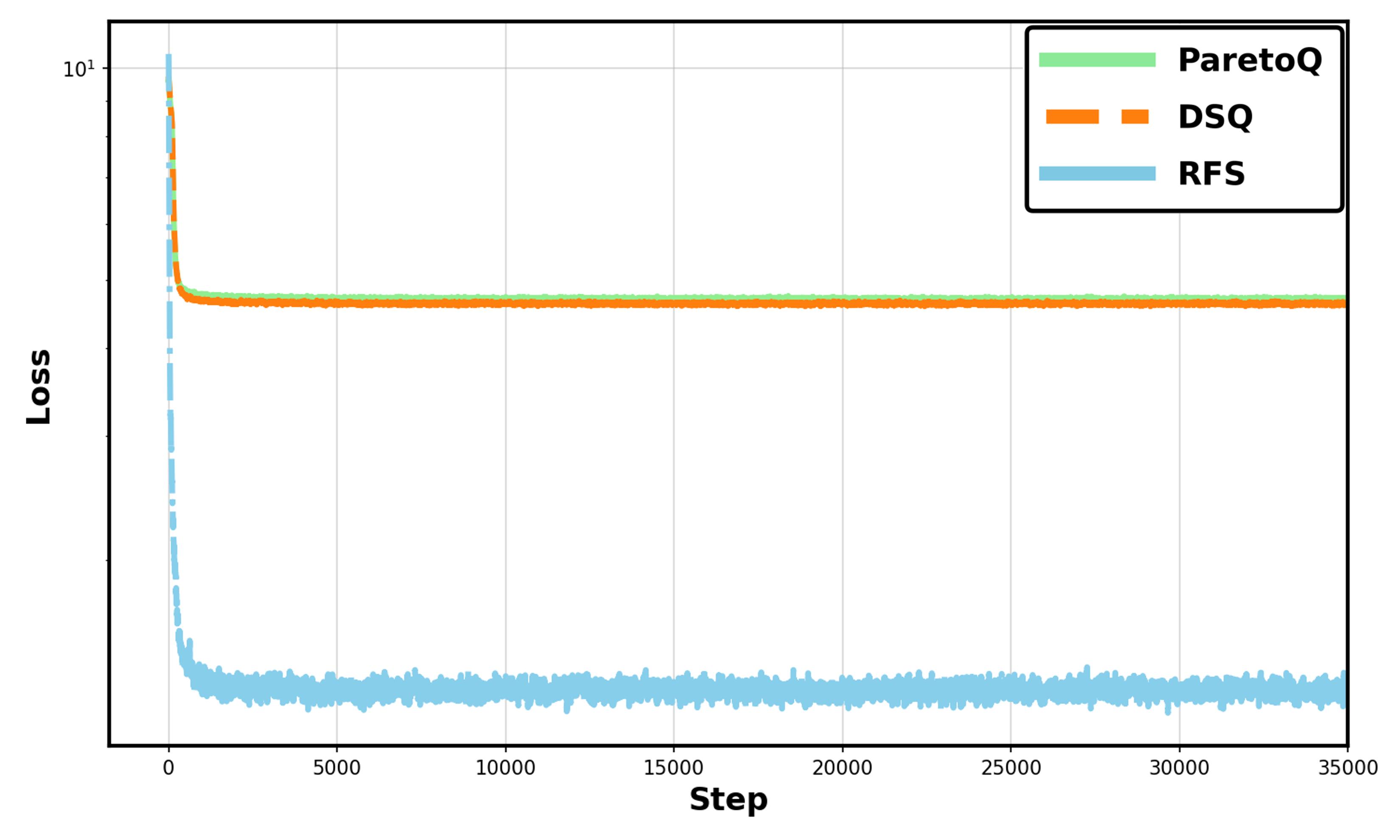}
        \includegraphics[width=0.49\linewidth]{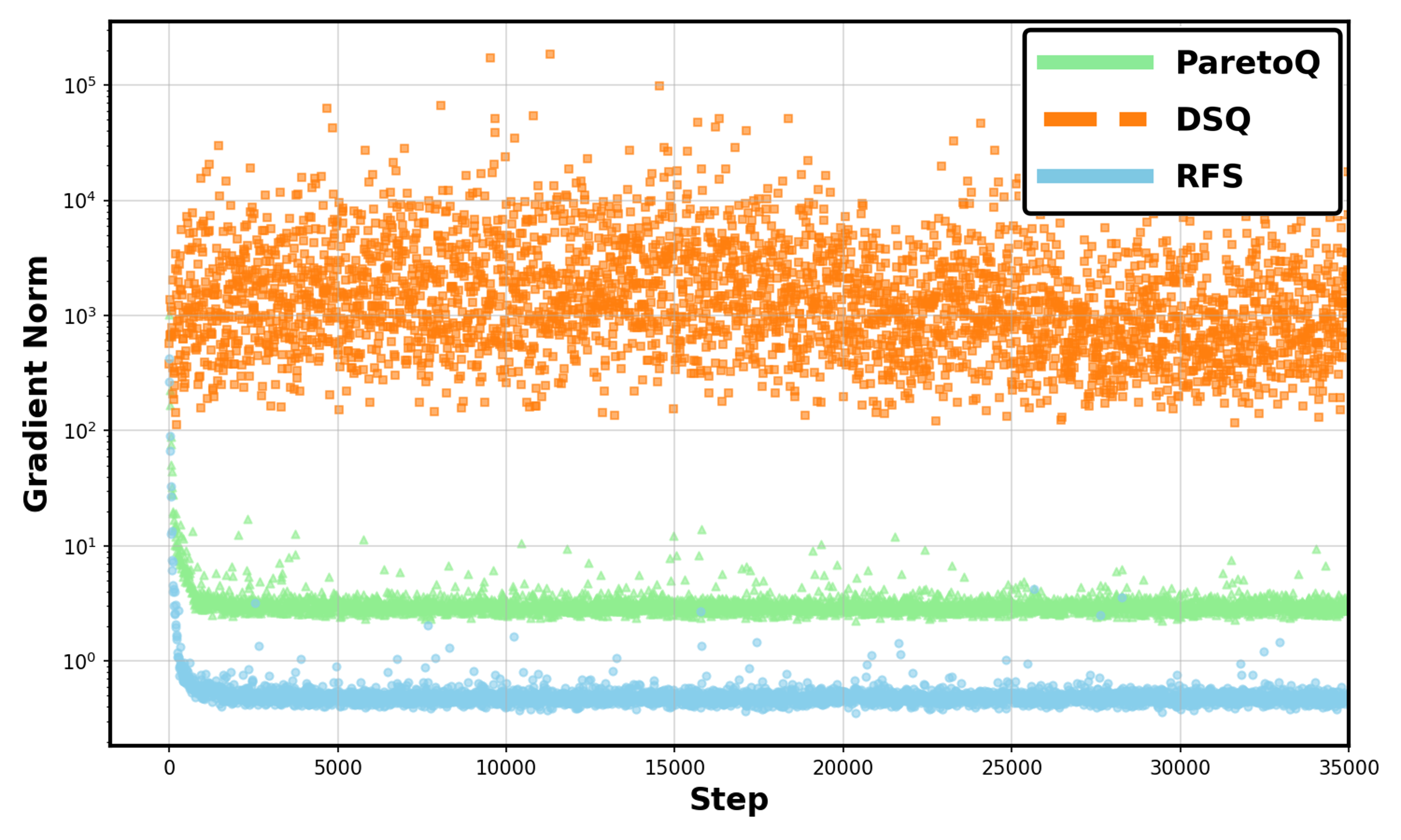}
        \vspace{-1.3em}
        \caption{Learning rate $1\times 10^{-5}$.}
        \label{fig:train_loss_comparison_lr1e-5}
    \end{subfigure}
    \begin{subfigure}[t]{\linewidth}
        \centering
        \includegraphics[width=0.49\linewidth]{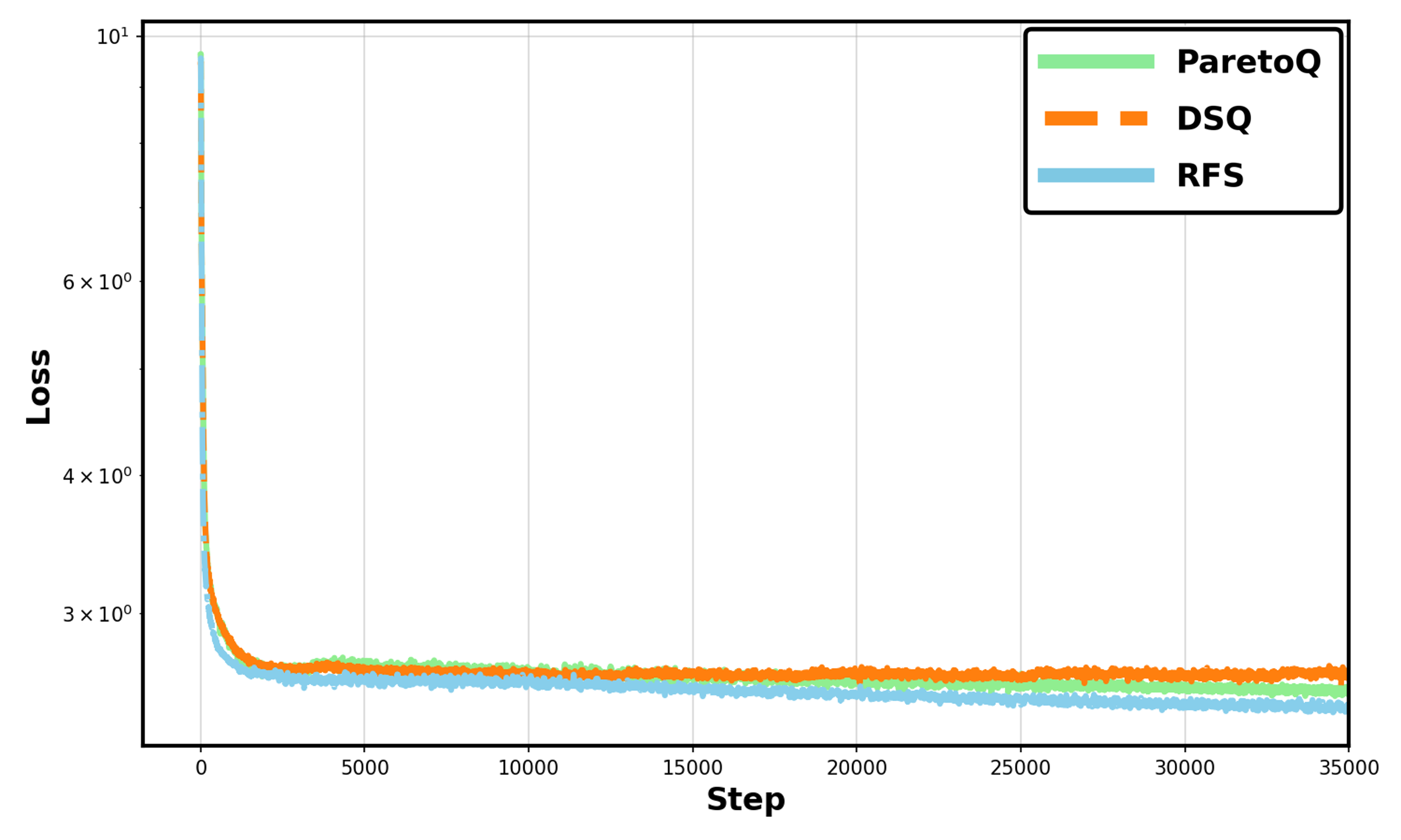}
        \includegraphics[width=0.49\linewidth]{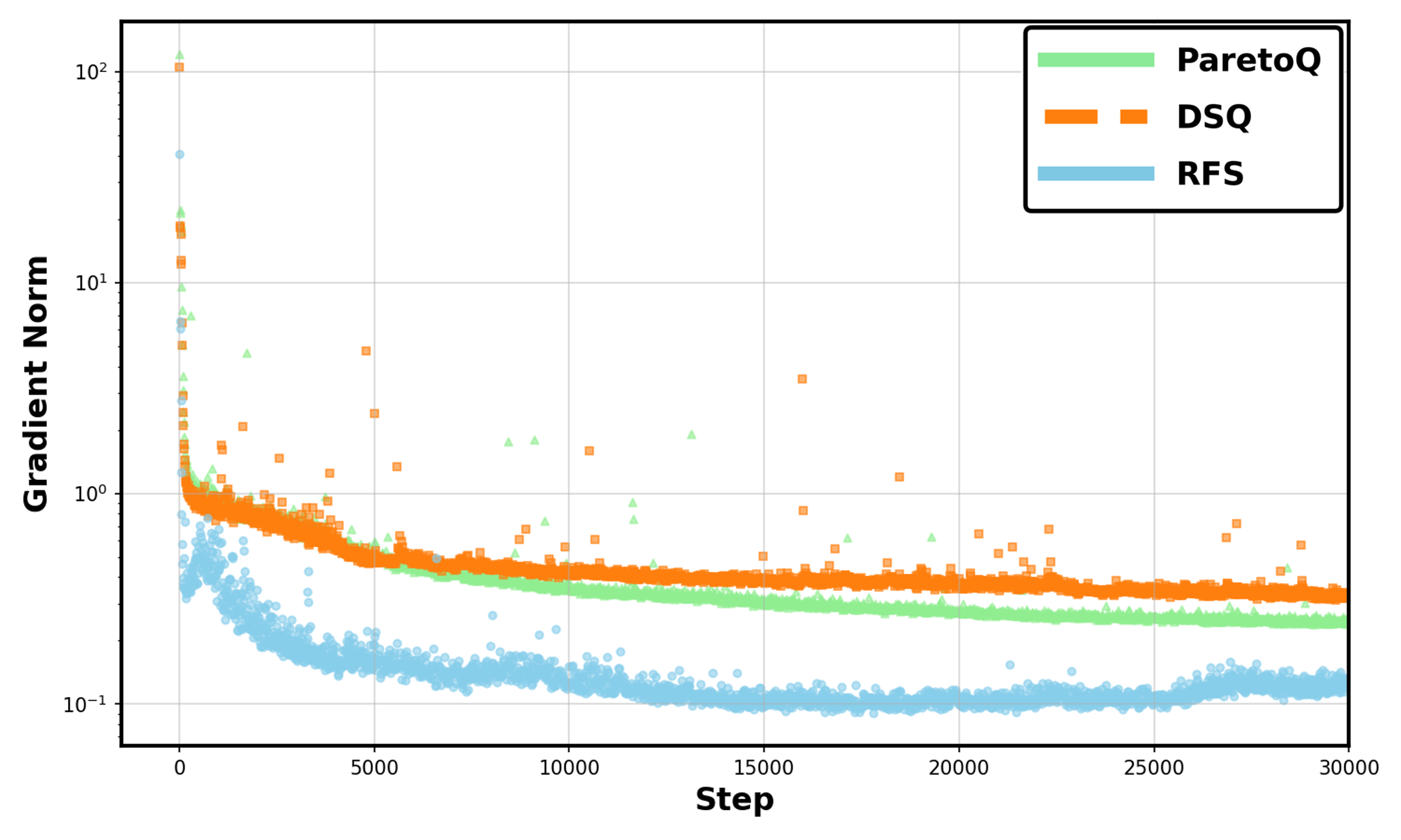}
        \vspace{-1.2em}
        \caption{Learning rate $2\times 10^{-4}$.}
        \vspace{-0.8em}
        \label{fig:train_loss_comparison_lr2e-4}
    \end{subfigure}
    \caption{\centering Training loss and gradient norm dynamics for LLaMA-3.2-1B under different learning rates.}
    \label{fig:train_loss_comparison}
    \vspace{-1em}
\end{wrapfigure}
\textbf{Gradient Dynamics and Convergence Behavior.} \autoref{fig:train_loss_comparison} empirically supports our theoretical analysis in Section~\ref{sec:theorem}. Across learning rates, \algacro{} exhibits smooth and well-behaved optimization, with steadily decreasing training loss and stable gradient norms throughout training. Consistent with \autoref{thm:best_L2_ste}, its smaller approximation error to the rotated rounding function provides more faithful optimization directions, leading to improved convergence and lower training loss. Moreover, \algacro{} maintains substantial gradient signals while avoiding extreme gradient outliers. In contrast, DSQ exhibits sharp gradient spikes and less stable optimization. This observation aligns with \autoref{thm:asymptotic_dsq}: the bounded gradient variance of \algacro{} prevents gradient explosion or premature vanishing and enables gradual gradient-norm decay.


\begin{wraptable}{r}{0.5\linewidth}
\vspace{-1.2em}
\centering
\caption{Gradient variance and WikiText-2 perplexity dynamic during W4A16 QAT.}
\label{tab:gradient_variance}
\resizebox{\linewidth}{!}{
\begin{tabular}{rccccc}
\toprule
\rowcolor{gray!20}
Step
& \textbf{\algacro{} PPL} $\downarrow$
& \textbf{\algacro{} Grad-Var} $\downarrow$
& DSQ PPL $\downarrow$
& DSQ Grad-Var $\downarrow$
& Ratio \\
\midrule
500    & \textbf{54.4} & 1.23e-9 & 61.3 & 5.66e-9 & \cellcolor{orange!20}4.60$\times$ \\
1,000  & \textbf{49.5} & 0.99e-9 & 61.4 & 1.93e-9 & \cellcolor{orange!20}1.95$\times$ \\
2,000  & \textbf{43.6} & 0.86e-9 & 73.7 & 1.98e-9 & \cellcolor{orange!20}2.30$\times$ \\
3,000  & \textbf{40.1} & 0.82e-9 & 62.7 & 2.00e-9 & \cellcolor{orange!20}2.44$\times$ \\
4,000  & \textbf{36.9} & 0.78e-9 & 59.2 & 1.96e-9 & \cellcolor{orange!20}2.51$\times$ \\
5,000  & \textbf{35.0} & 0.74e-9 & 57.4 & 1.94e-9 & \cellcolor{orange!20}2.62$\times$ \\
10,000 & \textbf{31.4} & 0.71e-9 & 50.0 & 1.91e-9 & \cellcolor{orange!20}2.69$\times$ \\
15,000 & \textbf{30.2} & 0.76e-9 & 49.9 & 1.91e-9 & \cellcolor{orange!20}2.51$\times$ \\
20,000 & \textbf{29.2} & 0.86e-9 & 49.4 & 2.03e-9 & \cellcolor{orange!20}2.36$\times$ \\
\bottomrule
\end{tabular}
}
\vspace{-1.0em}
\end{wraptable}
To further examine the optimization behavior of \algacro{}, we compare its gradient variance with DSQ at their actual operating points during W4 QAT of LLaMA-3.2-1B on FineWeb-Edu. We use the default RFS amplitude for \algacro{} and the scheduled sharpness for DSQ, and track both gradient variance and WikiText-2 perplexity throughout training. As shown in \autoref{tab:gradient_variance}, \algacro{} consistently exhibits \textbf{1.95--4.60$\times$ lower gradient variance} than DSQ throughout training.
This reduction is accompanied by substantially better optimization quality:
\algacro{} steadily reduces perplexity from 54.4 to 29.2, whereas DSQ exhibits
a non-monotonic trajectory and converges to a much higher perplexity of 49.4.
At the final checkpoint, \algacro{} maintains a \textbf{2.36$\times$ lower
gradient variance} while reducing perplexity by 20.2 points. These results
empirically support the connection between the lower-variance surrogate
gradients of \algacro{} and improved optimization quality.

\begin{figure*}[h]
    \centering
    \begin{subfigure}[t]{0.32\linewidth}
        \centering
        \includegraphics[height=3.5cm]{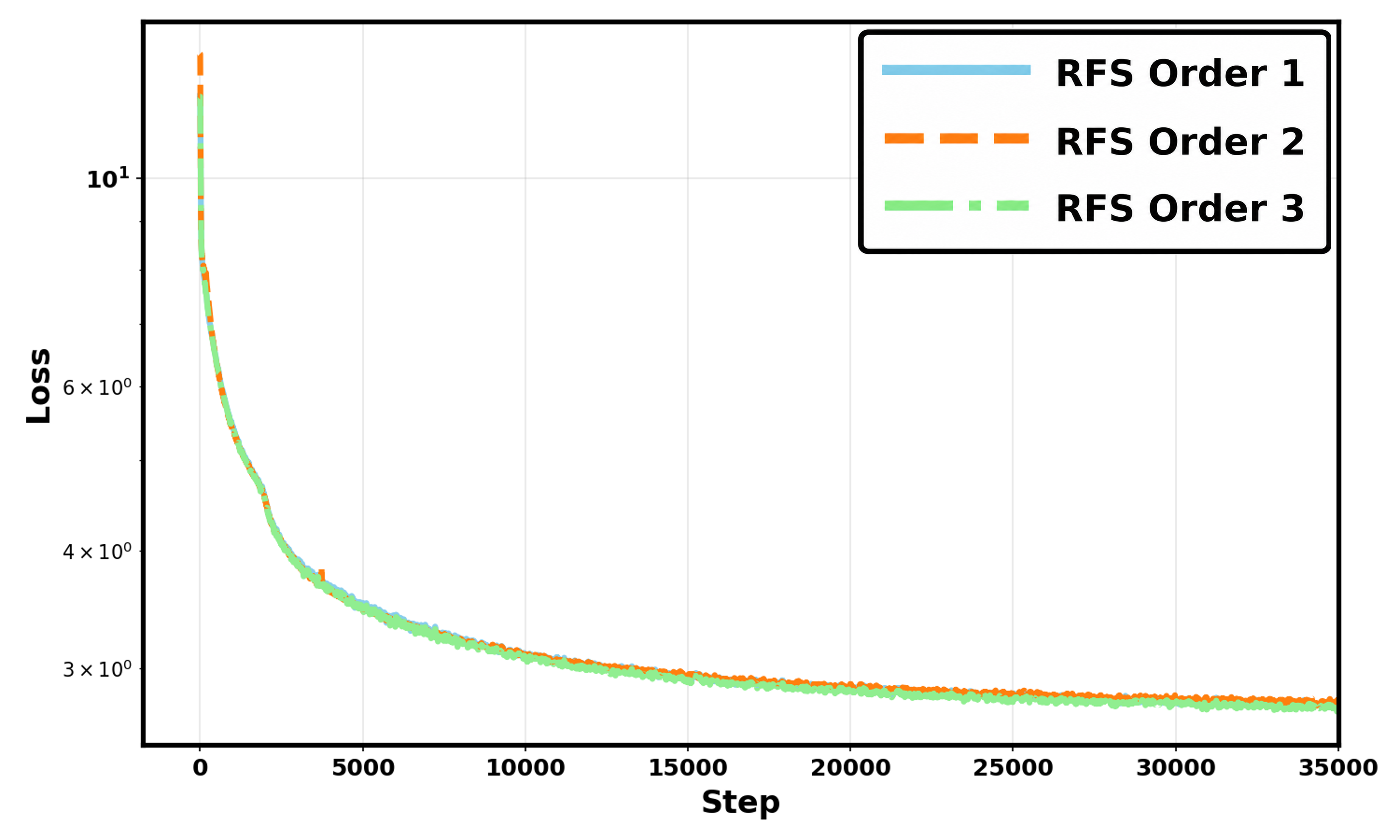}
        \caption{Training Loss}
        \label{fig:rdfs_loss}
    \end{subfigure}\hfill
    \begin{subfigure}[t]{0.32\linewidth}
        \centering
        \includegraphics[height=3.5cm]{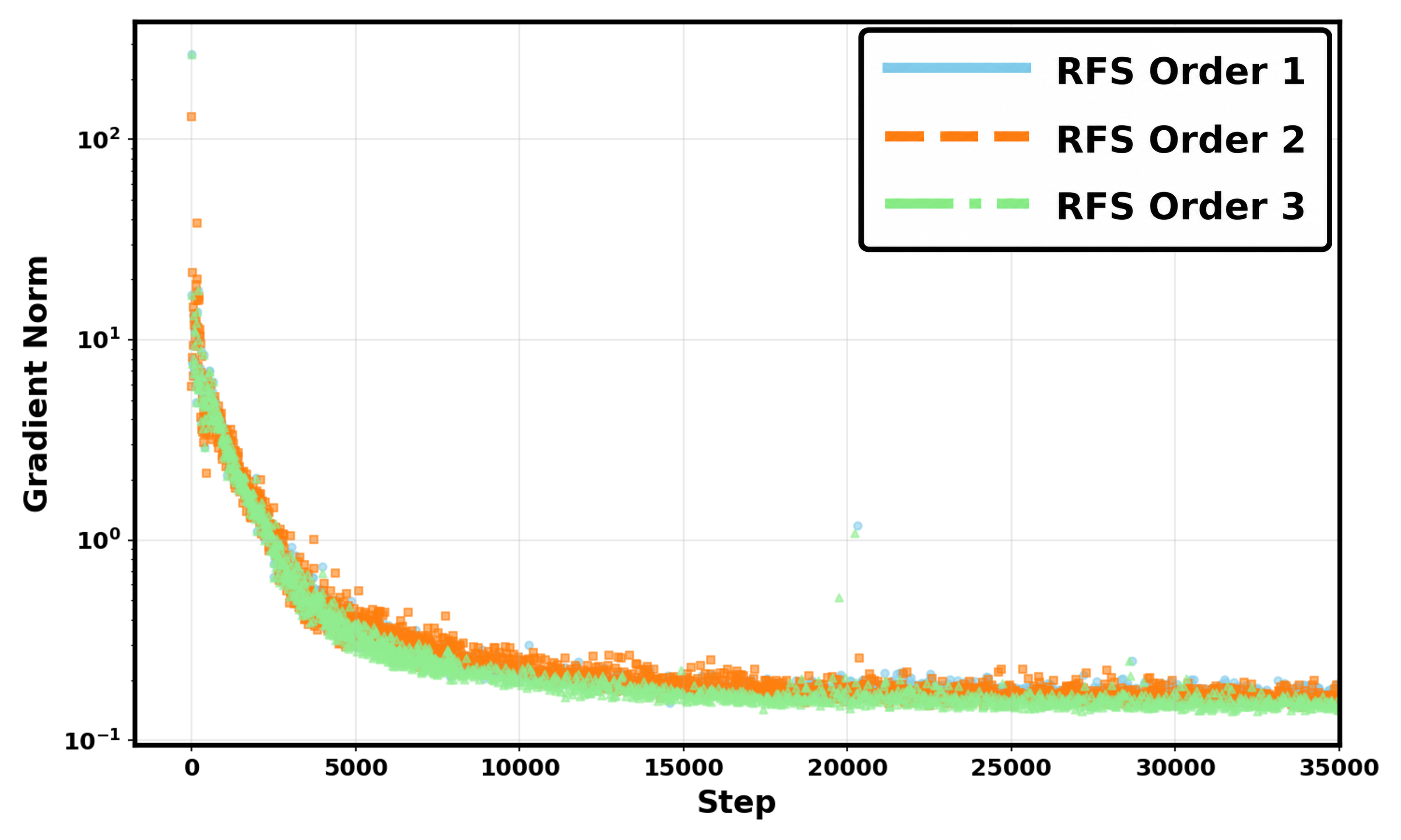}
        \caption{Gradient Norm}
        \label{fig:rdfs_gradnorm}
    \end{subfigure}\hfill
    \begin{subfigure}[t]{0.32\linewidth}
        \centering
        \includegraphics[height=3.55cm]{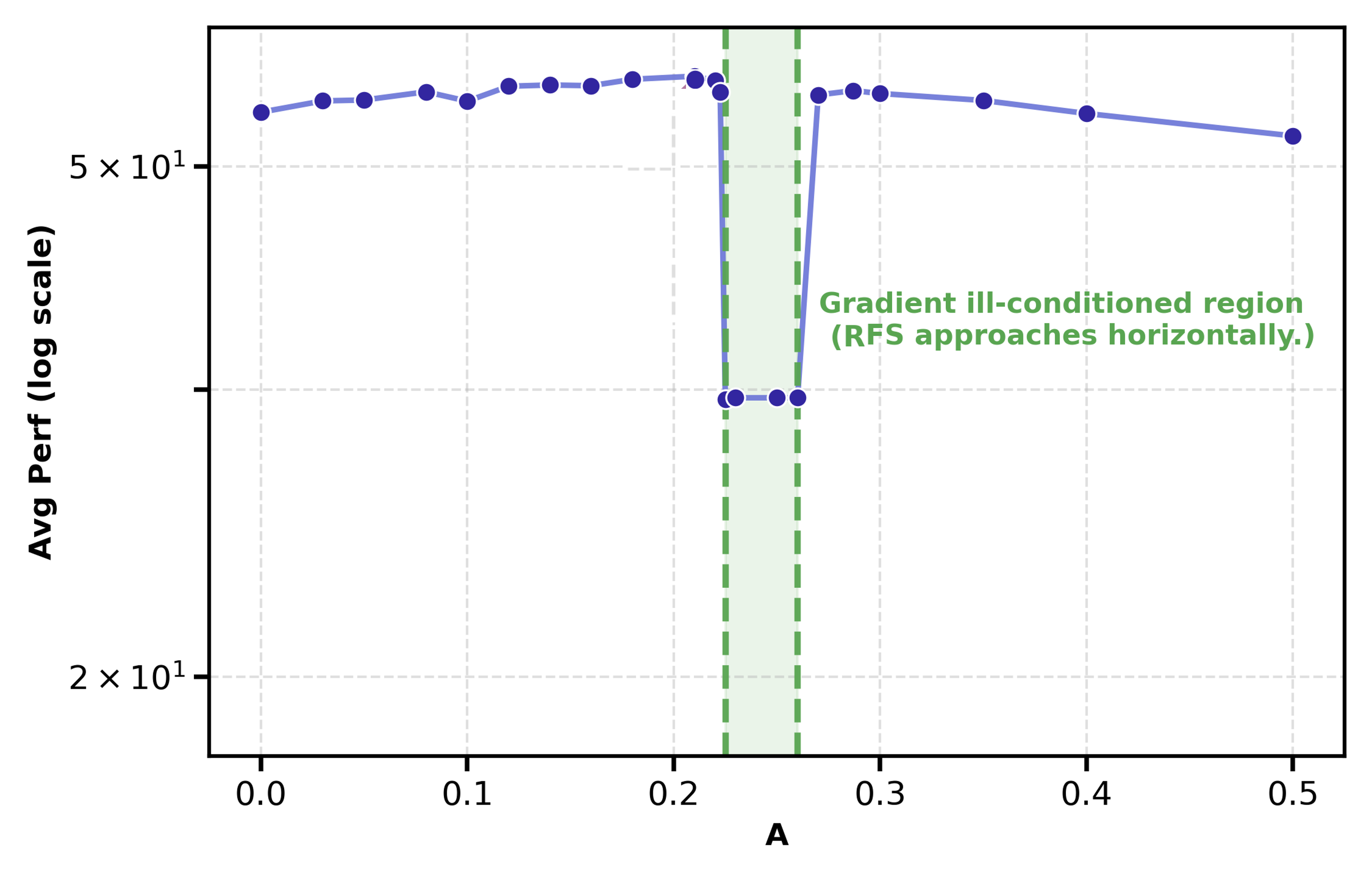}
        \caption{Amplitude Sensitivity}
        \label{fig:rdfs_amplitude}
    \end{subfigure}
    \vspace{-0.5em}
    \caption{Training dynamics and amplitude ablation of RFS.}
    \label{fig:rdfs_amp_orders_ablation}
\end{figure*}

\begin{wraptable}{r}{0.23\textwidth}
\centering
\vspace{-0.5em}
\caption{\small Fourier Order.}
\vspace{-0.5em}
\label{tab:rdfs_imagenet}
\resizebox{\linewidth}{!}{
\begin{tabular}{lccc}
\toprule
\rowcolor{gray!20} Fourier order & Mean $\pm$ Std\\
\midrule
M=0 & $59.93 \pm 0.14$ \\
M=1 & $60.05\pm 0.20$\\
M=2 & $59.84 \pm 0.39$\\
\bottomrule
\vspace{-2em}
\end{tabular}
}
\end{wraptable}
\textbf{Fourier Order of \algacro{}.}
Besides the controlled experiment in Section~\ref{sec:fourier_order}, we further studied the Fourier order $M$ on QAT in continuously pre-training. \autoref{fig:rdfs_loss} and \autoref{fig:rdfs_gradnorm} compare training dynamics across $M=0,1,2$ on 3-bit LLaMA-3.2-1B. The first-order approximation ($M=0$) already captures most of the performance. Higher-order  introduces finer structure of the quantization, but the empirical benefits are marginal and come with numerical complexity and unsmoothness induced by approaching the rounding function. This validates our choice of the first-order \algacro{} in \autoref{eq:rfs_first_order}, which balances approximation fidelity, optimization stability, and computational simplicity.

\textbf{Normalization for Activation \algacro{}.} We then isolate the effect of the normalization in the activation \algacro{}~\autoref{eq:activation_scale_gradient} by disabling it, using NWQ as the experimental setting. Without normalization, we observe a regression, as an outlying activation candidate can dominate and distort the overall signal. In particular, MobileNetV2 suffers about 3.5\% degradation on W3A3 relative to the NWQ baseline. Once normalization is enabled, \algacro{} resolves this aggregation issue and surpasses the NWQ baseline.

\textbf{Amplitude.} Finally, we vary the amplitude $A$ to empirically validate the damped amplitude design in Section~\ref{sec:rfs_conditioning}. As \autoref{fig:rdfs_amplitude}, the  results closely align with the theoretical characterization and reveal the presence of an ill-conditioned regime, where the surrogate curves become nearly tangential to horizontal plateaus to large amplitude. The default amplitude setting $A=0.184$ achieves strong performance, benefiting from an adequate approximation of rounding operator while maintaining stable and well-conditioned dynamics.

\vspace{-0.25em}
\section{Conclusion and Future Works}\label{sec:conclusion}
\vspace{-0.25em}


We introduce \algacro{}, a general surrogate-gradient framework that goes beyond STE by capturing the discrete structure of quantization while maintaining stable, well-conditioned optimization. Across diverse quantization formats and applications, \algacro{} consistently improves upon STE in QAT and PTQ. These results demonstrate that \algacro{} provides a simple, general, and effective approach to quantization.

\small
\bibliographystyle{plainnat}
\bibliography{reference}

\newpage
\appendix
\section{Author List}\label{sec:author_list}

Tianyi Chen$^{1\dagger}$,
Sihan Chen$^{2}$,
Xiaoyi Qu$^{3}$,
Dan Zhao$^{4}$,
Ruomei Yan$^{5}$,
Can Goksen$^{5}$,
Zhou Fang$^{1}$,
Jean-Pascal Billaud$^{1}$,
Maziar Sanjabi$^{1}$,
Jason Li$^{1}$,
Philippe Lacaille$^{1}$,
Zejun Huang$^{1}$,
Kunyu Cai$^{5}$,
Christina Huang$^{1}$,
Anil Ramakrishna$^{1}$,
Daqi Sun$^{1}$,
Mingfu Liang$^{1}$,
Kavosh Asadi$^{1}$,
Baekjin Kim$^{1}$,
Loki Chen$^{1}$,
Chongyang Bai$^{1}$,
Henry Ma$^{1}$,
Zaiwei Zhang$^{1}$,
Yanhui Guo$^{1}$,
Dian Yu$^{1}$,
Feng Qi$^{1}$,
Ankit Peshin$^{1}$,
Yufei Li$^{1}$,
Zhou Wang$^{1}$,
Kevin Huang$^{1}$,
Brooke Bian$^{1}$,
Zhe Xu$^{1}$,
Jongwoo Ko$^{5}$,
Pashmina Cameron$^{5}$,
Luming Liang$^{5}$,
Yuzhen Huang$^{1}$,
Shike Mei$^{1}$,
Yavuz Yetim$^{1}$,
Liyuan Li$^{1}$,
Chao Li$^{1}$
Gaoxiang Liu$^{1}$,
Sandeep Pandey$^{1}$,
Xi Liu$^{1\dagger}$,
Frank Shyu$^{1}$,
Luke Simon$^{1\dagger}$

$^{1}$ Meta
$^{2}$ Renmin University
$^{3}$ Lehigh University
$^{4}$ New York University
$^{5}$ Independent Researcher

$\dagger$ Corresponding Author \& Direction Lead

\section{More Related Works: Complementary but Orthogonal to \algacro{}}\label{appendix:more_related_works}

Recent works on post-training quantization (PTQ) focus on mitigating outliers and distribution skewness, which become increasingly problematic at lower bitwidths. Techniques such as function-preserving transformations and channel-wise clustering aim to reshape weight distributions so that uniform or centroid-based quantizers incur less error without modifying model parameters \citep{fptquant2025, skim2025,gu2025ultra}. QuaRot~\citep{ashkboos2024quarot}, SpinQuant~\citep{liu2024spinquant} assume that quantization error can be mitigated via orthogonal rotations that redistribute variance across dimensions. However, at ultra-low bitwidths, the dominant source of error shifts from distributional anisotropy to discretization-induced geometry collapse. The quantized space forms an extremely coarse discrete lattice in which many distinct directions become indistinguishable. Orthogonal rotations can redistribute variance but cannot increase the intrinsic angular resolution of the quantized space, and therefore cannot recover representational geometry lost through discretization. AWQ~\citep{lin2024awq} allocates quantization precision according to activation saliency by rescaling weight channels. This strategy better preserves semantically important subspaces and thus improves performance at moderate bitwidths. However, AWQ remains fundamentally limited by the discrete resolution of the quantized space: while it redistributes precision across channels, it cannot increase the number of representable states. Consequently, at ultra-low bitwidths, discretization-induced geometry collapse dominates, and channel-wise rescaling becomes insufficient to preserve fine-grained angular relationships in attention and representation spaces.

Beyond reshaping weight distributions, PTQ methods can directly optimize discretization decisions, for example by learning task-aware weight rounding assignments or by exploiting inter-layer dependencies to reduce accumulated quantization error across the network \citep{frantar2023gptq}. Although such approaches improve the fidelity of quantized models, they remain constrained by the fixed full-precision solution from which quantization begins.

While most PTQ methods aim to approximate full precision model as accurately as possible, QAT instead tries to learn a new model under low-bit constraints. However, as bitwidth decreases, STE-based training often becomes unstable or biased. Several works focus on improving training efficiency and scalability of QAT rather than altering the quantization operator itself; examples include block-wise or staged training schemes that reduce computational cost, as well as data-free distillation strategies that remove dependence on large calibration datasets \citep{llmqat2024, efficientqat2025}. Another thread leverages self-distillation objectives to stabilize sub-4-bit settings \citep{bitdistiller2024}.

A complementary line of work reformulates quantization as an approximation or decomposition problem. For instance, QBB represents weights as linear combinations of binary bases, replacing multiplications with additions while optimizing scales via distillation \citep{qbb2024,kim2023teacher}. LoRA-aware approaches such as LoftQ and IR-QLoRA integrate quantization with low-rank adaptation, either by alternating between quantization and decomposition or by explicitly preserving information through auxiliary connections \citep{loftq2024, irqlora2024}. Another body of work treats quantization through stochastic or noise-based perspectives, aiming to avoid hard discrete operators during training such as DiffQ which introduces pseudo quantization noise to approximate quantization effects \citep{diffq2022}. Similarly, stochastic differentiable quantizations have bitwidths sampled probabilistically and optimized via reparameterization \citep{sdq2022}.

Differentiable and soft quantization methods more directly target the rounding operation by introducing continuous relaxations. DSQ is a representative example, utilizing parameterized smooth function whose sharpness increases during training \citep{gong2019dsq}. DSMM \citep{dsmm2024} introduces a differentiable soft min-max loss to reduce weight ranges by making max/min approximations differentiable and learnable.

Other work treats quantization through stochastic or noise-based perspectives. NICE~\citep{baskin2021nice} combines quantization-noise injection with learned clamping to improve low-bit training, while DiffQ replaces quantization during training with independent pseudo-quantization noise, providing an STE-free differentiable surrogate that additionally enables end-to-end optimization of bitwidths \citep{defossez2021differentiable}. While these approaches mitigate the biased gradients associated with hard rounding, their continuous noise surrogates approximate the effect of quantization rather than optimizing directly over the discrete quantized representation.

Recent work pushes differentiable quantization further by explicitly optimizing bitwidths or noise scales as continuous variables. GDNSQ \citep{gdnsq2025} frames quantization as a smooth constrained optimization over effective bitwidths, combining STE-style estimators with gradual noise scheduling and distillation losses. Floating-point oriented frameworks \citep{difffpq2025} extend pseudo-quantization training to mixed floating-point formats, enabling differentiable optimization of mantissa and exponent precisions. Other works provide scaling laws and diagnostics to assess failure modes at low-bit regimes \citep{paretoq2025, beyondoutliers2025}. However, a key challenge in low-bit QAT that remains lies in reconciling with stable, informative gradients.

\section{Proofs for the theorems}

\subsection{Proof of Theorem~\ref{thm:best_L2_ste}}\label{sec:proof_ste_special_rfs}
\begin{proof}
We first prove part (i). The Fourier coefficients of $f$ on the interval $[0,T]$ are defined by
\begin{equation}\label{eq:fourier_inner_products}
\begin{aligned}
\alpha_0 &= \frac{1}{T} \int_0^T f(u)\,du, \\
\alpha_k &= \frac{2}{T} \int_0^T
f(u)\cos\!\left(\frac{2\pi k u}{T}\right)du, \text{for } k\geq 1, \\
\qquad
\beta_k &= \frac{2}{T} \int_0^T f(u)\sin\!\left(\frac{2\pi k u}{T}\right)du, \text{for } k\geq 1.
\end{aligned}
\end{equation}

Note that we have, for $j, k \geq 1$,
\begin{equation}\label{eq:sin_cos_relation}
\begin{aligned}
& \int_0^T \cos\!\left(\frac{2\pi j u}{T}\right)\cos\!\left(\frac{2\pi k u}{T}\right)du = \frac{T}{2}\delta_{jk}, \quad
\int_0^T \sin\!\left(\frac{2\pi j u}{T}\right)\sin\!\left(\frac{2\pi k u}{T}\right)du = \frac{T}{2}\delta_{jk}, \\ & \quad \quad \quad \quad \quad \quad \quad \quad \quad \quad \quad \quad
\int_0^T \cos\!\left(\frac{2\pi j u}{T}\right)\sin\!\left(\frac{2\pi k u}{T}\right)du = 0,
\end{aligned}
\end{equation}
where $\delta_{jk}$ is the Kronecker delta and it is equal to $1$ if $j=k$ and $0$ otherwise.

Now let $h \in \mathcal{H}_M$ be an arbitrary trigonometric polynomial of the form
\[
h(u) = a_0 + \sum_{k=1}^M \left[a_k \cos\!\left(\frac{2\pi k u}{T}\right) + b_k \sin\!\left(\frac{2\pi k u}{T}\right)\right].
\]
Expanding the squared $L^2$ norm error $\|f - h\|_{L^2}^2$, we have that
\begin{equation}\label{eq:error_expansion}
\|f - h\|_{L^2}^2 = \|f\|_{L^2}^2 - 2\langle f, h \rangle_{L^2} + \|h\|_{L^2}^2.
\end{equation}
For the inner product $\langle f, h \rangle_{L^2}$ in~\autoref{eq:error_expansion}, we have from~\autoref{eq:fourier_inner_products} that
\begin{equation}\label{eq:inner_product_f_g}
\begin{aligned}
\langle f, h \rangle_{L^2} &= \int_0^T f(u) \left[a_0 + \sum_{k=1}^M \left(a_k \cos\!\left(\frac{2\pi k u}{T}\right) + b_k \sin\!\left(\frac{2\pi k u}{T}\right)\right)\right] du \\
&= a_0 \int_0^T f(u)\, du + \sum_{k=1}^M \left[a_k \int_0^T f(u) \cos\!\left(\frac{2\pi k u}{T}\right) du + b_k \int_0^T f(u) \sin\!\left(\frac{2\pi k u}{T}\right) du\right] \\
&= T\alpha_0 a_0 + \frac{T}{2}\sum_{k=1}^M (\alpha_k a_k + \beta_k b_k).
\end{aligned}
\end{equation}
For the squared norm $\|h\|_{L^2}^2$ in~\autoref{eq:error_expansion}, we have from~\autoref{eq:sin_cos_relation} that
\begin{equation}\label{eq:g_norm_squared}
\begin{aligned}
\|h\|_{L^2}^2 =& \int_0^T \left[a_0 + \sum_{k=1}^M \left(a_k \cos\!\left(\frac{2\pi k u}{T}\right) + b_k \sin\!\left(\frac{2\pi k u}{T}\right)\right)\right]^2 du. \\
= &a_0^2 \cdot T + \sum_{k=1}^M \left[a_k^2 \cdot \frac{T}{2} + b_k^2 \cdot \frac{T}{2}\right] = Ta_0^2 + \frac{T}{2}\sum_{k=1}^M (a_k^2 + b_k^2)
\end{aligned}
\end{equation}
It then follows from~\autoref{eq:error_expansion},~\autoref{eq:inner_product_f_g} and~\autoref{eq:g_norm_squared} that
\begin{equation}\label{eq:error_formula}
\begin{aligned}
\|f - h\|_{L^2}^2 &= \|f\|_{L^2}^2 - 2\left[T\alpha_0 a_0 + \frac{T}{2}\sum_{k=1}^M (\alpha_k a_k + \beta_k b_k)\right] + Ta_0^2 + \frac{T}{2}\sum_{k=1}^M (a_k^2 + b_k^2) \\
&= \|f\|_{L^2}^2 + T(a_0^2 - 2\alpha_0 a_0) + \frac{T}{2}\sum_{k=1}^M \left[(a_k^2 - 2\alpha_k a_k) + (b_k^2 - 2\beta_k b_k)\right] \\
&= \|f\|_{L^2}^2 - T\alpha_0^2 - \frac{T}{2}\sum_{k=1}^M (\alpha_k^2 + \beta_k^2) + T(\alpha_0 - a_0)^2 + \frac{T}{2}\sum_{k=1}^M \left[(\alpha_k - a_k)^2 + (\beta_k - b_k)^2\right].
\end{aligned}
\end{equation}
Recall that the $M$th partial Fourier sum is
\begin{equation}\label{eq:partial_fourier_sum}
f_M(u) = \alpha_0 + \sum_{k=1}^M \left[\alpha_k \cos\!\left(\frac{2\pi k u}{T}\right) + \beta_k \sin\!\left(\frac{2\pi k u}{T}\right)\right].
\end{equation}
Replacing $h$ in $\|f - h\|_{L^2}^2$ with $f_M$ given in~\autoref{eq:partial_fourier_sum}, we have that
\begin{equation}\label{eq:L2_error_fn}
\|f - f_M\|_{L^2}^2 = \|f\|_{L^2}^2 - T\alpha_0^2 - \frac{T}{2}\sum_{k=1}^M (\alpha_k^2 + \beta_k^2).
\end{equation}
Substituting~\autoref{eq:L2_error_fn} back into~\autoref{eq:error_formula}, we obtain
\begin{equation}\label{eq:final_error_form}
\|f - h\|_{L^2}^2 = \|f - f_M\|_{L^2}^2 + T(\alpha_0 - a_0)^2 + \frac{T}{2}\sum_{k=1}^M \left[(\alpha_k - a_k)^2 + (\beta_k - b_k)^2\right].
\end{equation}
Since all terms on the right-hand side of~\autoref{eq:final_error_form} beyond $\|f - f_M\|_{L^2}^2$ are non-negative, it follows that $\|f - h\|_{L^2}^2 \geq \|f - f_M\|_{L^2}^2$ for all $h \in \mathcal{H}_M$. Moreover, equality holds if and only if $\alpha_0 = a_0$, $\alpha_k = a_k$ and $\beta_k = b_k$ for all $k \in \{1, \cdots, n\}$. This establishes that $f_M$ is the unique minimizer of the $L^2$ approximation error over $\mathcal{G}_M$, which completes the first part of the proof.

We next prove part (ii). In the first part of the proof, we have shown that
\[
\|f - f_M\|_{L^2}^2 = \|f\|_{L^2}^2 - T\alpha_0^2 - \frac{T}{2}\sum_{k=1}^M (\alpha_k^2 + \beta_k^2).
\]
In particular, for $M = 0$, this gives $\|f - f_0\|_{L^2}^2 = \|f\|_{L^2}^2 - Ta_0^2$. Taking the difference between $\|f - f_0\|_{L^2}^2$ and $\|f - f_M\|_{L^2}^2$, we obtain
\begin{equation}\label{eq:difference}
\|f - f_0\|_{L^2}^2 - \|f - f_M\|_{L^2}^2 = \frac{T}{2}\sum_{k=1}^M (\alpha_k^2 + \beta_k^2).
\end{equation}
Since each term at the right-hand side of~\autoref{eq:difference} is non-negative, we have $\|f - f_M\|_{L^2} \leq \|f - f_0\|_{L^2}$ for all $M \geq 0$, with strict inequality if and only if at least one of $\alpha_1, \beta_1, \ldots, \alpha_n, \beta_n$ is non-zero.

It then remains to show that at least one of $\alpha_1, \beta_1, \ldots, \alpha_n, \beta_n$ is non-zero is equivalent to the statement that $f$ is not equal to constant almost everywhere on $[0,T]$. We will prove the contrapositive statement. First recall that the constant functions on $[0,T]$ form the one-dimensional subspace
\[
\operatorname{span}\{1\} \subset L^2([0,T]).
\]
Suppose that $f$ is equal to a constant almost everywhere on $[0,T]$. Since $\cos(2\pi k u/T)$ and $\sin(2\pi k u/T)$ are orthogonal to constant functions in the space $L^2([0,T])$, $\alpha_k = \beta_k = 0$ for all $k \geq 1$. It then follows that $f(u)=\alpha_0$ almost everywhere. Conversely, suppose that for all $k \geq 1$, $\alpha_k = \beta_k = 0$. Then the Fourier series of $f$ reduces to the constant term $\alpha_0$, and the partial Fourier sums satisfy that for all $M \in \mathbb{N}$, $f_M(u) = \alpha_0$.

Since $f_M \to f \in L^2([0,T])$, it follows that $f = \alpha_0$ almost everywhere on $[0,T]$. Therefore, at least one of $\alpha_1,\beta_1,\ldots,\alpha_n,\beta_n$ being nonzero is equivalent to $f$ not being almost everywhere equal to a constant function on $[0,T]$. This completes the proof of part~(ii) and hence the theorem.
\end{proof}


\subsection{Proof of Theorem~\ref{thm:asymptotic_dsq}}\label{appendix:thm_stability}
To prove Theorem~\ref{thm:asymptotic_dsq}, we proceed in three steps. First, we derive the DSQ gradient, as stated in Lemma~\ref{lemma:dsq_gradient}. Next, we establish the expectation and variance formulas for the DSQ and RFS schemes, respectively, which are given in Lemma~\ref{lem:exp-var}. Finally, we complete the proof of Theorem~\ref{thm:asymptotic_dsq} by combining these results.

\paragraph{DSQ details.} To address the non-differentiability of standard quantization, DSQ introduces a smooth asymptotic function $\phi(\cdot)$ that approximates each step of the uniform staircase quantizer. Specifically, the clipping range $[l, u]$ is uniformly partitioned into $2^b - 1$ intervals with width as $\Delta = \frac{u - l}{2^b - 1}$ and the $i$-th quantization interval defined as
\begin{equation*}
P_i = [\, l + i\Delta,\; l + (i+1)\Delta), i \in \{0, \dots, 2^b - 2\}.
\end{equation*}
For an input $x \in P_i$, the smooth approximation is given by
\begin{equation}\label{eq:smooth-approx}
\phi(x) = s \cdot \tanh\big(k(x - m_i)\big),
\end{equation}
where $m_i=l + (i + \frac{1}{2})\Delta$ denotes the midpoint of $i$-th quantization interval $P_i$, and scaling factor
$s=\frac{1}{\tanh ((k\Delta)/2)}$ensures continuity of $\phi(\cdot)$ across adjacent intervals. The parameter $k$ controls the sharpness of the approximation, with larger values yielding a closer match to the hard staircase quantizer. To allow learnable control over the quantization sharpness, DSQ introduces a variable $\alpha \in (0,1)$, which measures the approximation gap between soft and hard quantization and is defined as
\begin{equation}\label{eq:alpha-parameterize}
\alpha = 1 - \tanh\left(\tfrac{1}{2}k\Delta\right).
\end{equation}
Under this parameterization, the asymptotic function is fully determined by $\alpha$ and $\Delta$ with
\begin{equation}\label{eq:relation-s-k-alpha}
s = \frac{1}{1 - \alpha},
\qquad
k = \frac{1}{\Delta}\ln\left(\frac{2 - \alpha}{\alpha}\right).
\end{equation}
Combining~\eqref{eq:alpha-parameterize} and~\eqref{eq:relation-s-k-alpha} allows us to have the identity
\begin{equation}\label{eq:alpha-identity}
\alpha = 1 - \tanh\left(\frac{1}{2}\ln\left(\frac{2 - \alpha}{\alpha}\right)\right).
\end{equation}
Based on the asymptotic function $\phi(\cdot)$, the differentiable soft quantization (DSQ) function is defined as
\begin{equation}\label{eq:dsq-def}
Q_{\mathrm{DSQ}}(x) =
\begin{cases}
l, & x < l, \\
u, & x > u, \\
l + \Delta\left(i + \dfrac{\phi(x) + 1}{2}\right), & x \in P_i.
\end{cases}
\end{equation}

Having established the DSQ formulation, we first derive the gradient of the DSQ function.
\begin{lemma}[DSQ Gradient]
\label{lemma:dsq_gradient}
Given the input $x \in P_i$, the gradient of the differentiable soft quantization function $Q_{\mathrm{DSQ}}(x)$ defined in~\eqref{eq:dsq-def} is
\begin{equation}\label{eq:dsq-grad}
\gdsq(x) = \frac{\partial Q_{\mathrm{DSQ}}(x)}{\partial x} = \frac{\ln\left(\frac{2-\alpha}{\alpha}\right)}{2(1-\alpha)} \cdot \mathrm{sech}^2\left(\frac{\ln\left(\frac{2-\alpha}{\alpha}\right)}{\Delta}(x - m_i)\right)
\end{equation}
\end{lemma}
\begin{proof}
Using the definition of DSQ function (See~\eqref{eq:dsq-def}) and the fact that $\frac{d}{du}\tanh(u) = \mathrm{sech}^2(u)$, we obtain that for all $x \in P_i$,
\begin{equation*}
\frac{\partial Q_{\mathrm{DSQ}}(x)}{\partial x} = \frac{\Delta}{2} \cdot s \cdot k \cdot \mathrm{sech}^2(k(x - m_i)).
\end{equation*}
Substituting $s = \frac{1}{1-\alpha}$ and $k = \frac{1}{\Delta}\ln\left(\frac{2 - \alpha}{\alpha}\right)$ provided in~\eqref{eq:relation-s-k-alpha} yields the result~\eqref{eq:dsq-grad}, which completes the proof.
\end{proof}

We first present several existing integral results, which will be used to derive the expectation and variance of the RFS and DSQ schemes, respectively.
\begin{lemma}\label{lem:useful-integrals}
The following integral identities hold:
\begin{enumerate}
\item[(i)] If $c^2 < 1$, then
\begin{equation*}
\int_{-\frac{\pi}{2}}^{\frac{\pi}{2}} \frac{1}{1+c\cos x} dx = \frac{4}{\sqrt{1-c^2}} \arctan\left(\sqrt{\frac{1-c}{1+c}}\right).
\end{equation*}
\item[(ii)] If $c^2 < 1$, then
\begin{equation*}
\int_{-\frac{\pi}{2}}^{\frac{\pi}{2}} \frac{1}{(1+c\cos x)^2} dx = \frac{4}{(1-c^2)^{3/2}}\arctan\left(\sqrt{\frac{1-c}{1+c}}\right) - \frac{2c}{1-c^2}.
\end{equation*}
\item[(iii)] Given any $c>0$,
\begin{equation*}
\int_{-c}^{c} \text{sech}^4(x) dx = 2\left(\tanh(c) -\frac{\tanh^3(c)}{3}\right).
\end{equation*}
\end{enumerate}
\end{lemma}
\begin{proof}
(i) Using the result from~\cite{gradshteyn2007table} and the fact that $c^2< 1$, we have that
\begin{equation*}
\int_{-\pi/2}^{\pi/2} \frac{1}{1+c\cos x} dx = \left. \frac{2}{\sqrt{1 - c^2}} \arctan \left(\frac{(1-c)\tan\left(\frac{x}{2}\right)}{\sqrt{1-c^2}}\right) \right|_{-\pi/2}^{\pi/2} = \frac{4}{\sqrt{1-c^2}} \arctan\left(\sqrt{\frac{1-c}{1+c}}\right),
\end{equation*}
as claimed. \\
(ii) It follows from~\cite{gradshteyn2007table} and the fact that $c^2 < 1$ that
\begin{equation*}
\begin{aligned}
\int_{-\pi/2}^{\pi/2} \frac{1}{(1+c\cos x)^2} dx &= -\frac{1}{1-c^2} \left\{\frac{c\sin(x)}{1 + c\cdot\cos(x)} - \frac{2}{\sqrt{1 - c^2}} \arctan \left(\frac{(1-c)\tan\left(\frac{x}{2}\right)}{\sqrt{1-c^2}}\right)\right\}\Bigg|_{-\pi/2}^{\pi/2} \\
&= \frac{4}{(1-c^2)^{3/2}}\arctan\left(\sqrt{\frac{1-c}{1+c}}\right) - \frac{2c}{1-c^2},
\end{aligned}
\end{equation*}
as claimed. \\
(iii) Let $u = \tanh(x)$ and this gives $du = \mathrm{sech}^2(x)\ dx$. It then follows from the fact that $\mathrm{sech}^4(x) = \mathrm{sech}^2(x) \cdot (1 - \tanh^2(x))$ that
\begin{equation*}
\int_{-c}^{c} \mathrm{sech}^4(x)\, dx = \int_{\tanh(-c)}^{\tanh(c)} (1 - u^2)\, du = \left(u - \frac{u^3}{3}\right) \Bigg|_{\tanh(-c)}^{\tanh(c)} = 2\left(\tanh(c) -\frac{\tanh^3(c)}{3}\right),
\end{equation*}
as claimed.
\end{proof}
With these integral identities, we can now derive closed-form expressions for the statistical properties of each gradient estimator. The following lemma provides the expectation and variance under uniform sampling.
\begin{lemma}[Expectation and variance]\label{lem:exp-var}
The expectation and variance of the gradient estimators under DSQ and RFS schemes are given as follows.
\begin{enumerate}
\item \textbf{(DSQ)}
\begin{equation*}
\begin{aligned}
\E_{x \sim U(l,u)}[g_{\mathrm{DSQ}}(x;\alpha)] = 1,
\Var_{x \sim U(l,u)}[g_{\mathrm{DSQ}}(x;\alpha)]= \frac{\ln\!\left(\frac{2-\alpha}{\alpha}\right)
\left(3-(1-\alpha)^2\right)}{6(1-\alpha)} - 1 .
\end{aligned}
\end{equation*}

\item \textbf{(RFS)}
Let $c = \sqrt{2}\pi A$ with $A \in \bigl(0,\frac{1}{\sqrt{2}\pi}\bigr)$. Then,
\begin{equation*}
\begin{aligned}
\E_{x \sim U(l,u)}[g_{\emph{\algacro{}}}(x;A)]
&= \frac{8}{\pi\sqrt{1-c^2}}
\arctan\!\left(\sqrt{\frac{1-c}{1+c}}\right) - 1, \\
\Var_{x \sim U(l,u)}[g_{\emph{\algacro{}}}(x;A)]
&= \frac{16c^2}{\pi(1-c^2)^{3/2}}
\arctan\!\left(\sqrt{\frac{1-c}{1+c}}\right)
- \frac{8c}{\pi(1-c^2)} + \\
& \ \ \ 1
- \left(
\frac{8}{\pi\sqrt{1-c^2}}
\arctan\!\left(\sqrt{\frac{1-c}{1+c}}\right) - 1
\right)^2.
\end{aligned}
\end{equation*}
\end{enumerate}
\end{lemma}
\begin{proof}
For notation brevity, we use $\E[\cdot]$ to denote $\E_{x \sim U(l, u)}[\cdot]$ and $\Var[\cdot]$ to denote $\Var_{x \sim U(l, u)}[\cdot]$. Let $\beta = \In(\frac{2-\alpha}{\alpha})$.

\paragraph{DSQ Expectation.}
We have from Lemma~\ref{lemma:dsq_gradient}, change of variable trick, the fact that range $[l,u]$ has $2^b-1$ interval with length $\Delta$, $\frac{d}{dx}\tanh(x) = \text{sech}^2(x)$, and~\eqref{eq:alpha-identity} that
\begin{equation}\label{eq:dsq-first-moment}
\begin{aligned}
\E[\gdsq(x;\alpha)] &= \sum_{i=0}^{2^b - 2}\int_{m_i - \frac{\Delta}{2}}^{m_i + \frac{\Delta}{2}} \frac{\beta}{2(1-\alpha)} \cdot \mathrm{sech}^2\left(\frac{\beta}{\Delta}(x - m_i)\right) \cdot \frac{1}{u-l} dx \\
&= \sum_{i=0}^{2^b - 2}\int_{-\frac{\Delta}{2}}^{\frac{\Delta}{2}} \frac{\beta}{2(1-\alpha)} \cdot \mathrm{sech}^2\left(\frac{\beta}{\Delta}x \right) \cdot \frac{1}{u-l} dx \\
&= \cdot \frac{2^b - 1}{u-l}\int_{-\frac{\Delta}{2}}^{\frac{\Delta}{2}} \frac{\beta}{2(1-\alpha)} \cdot \mathrm{sech}^2\left(\frac{\beta}{\Delta}x \right) dx \\
&= \frac{1}{\Delta} \int_{-\frac{\Delta}{2}}^{\frac{\Delta}{2}} \frac{\beta}{2(1-\alpha)} \cdot \mathrm{sech}^2\left(\frac{\beta}{\Delta}x\right) dx \\
&= \frac{1}{\Delta} \cdot \frac{\beta}{2(1-\alpha)} \cdot \frac{\Delta}{\beta} \cdot \left.\tanh\left(\frac{\beta}{\Delta} x\right)\right|_{-\frac{\Delta}{2}}^{\frac{\Delta}{2}} \\
&=  \frac{1}{1-\alpha} \mathrm{tanh}\left(\frac{\beta}{2}\right) = \frac{1}{1-\alpha} \mathrm{tanh}\left(\frac{1}{2}\ln\left(\frac{2-\alpha}{\alpha}\right)\right)=1.
\end{aligned}
\end{equation}
\paragraph{DSQ Variance.} To compute DSQ variance, one first need to compute the second order moment of random variable $\gdsq(x;\alpha)$. We have from Lemma~\ref{lemma:dsq_gradient}, change of variable trick, the fact that range $[l,u]$ has $2^b-1$ interval with length $\Delta$, Lemma~\ref{lem:useful-integrals}(iii), and~\eqref{eq:alpha-identity} that
\begin{equation}\label{eq:dsq-second-moment}
\begin{aligned}
\E[\gdsq^2(x;\alpha)] &= \sum_{i=0}^{2^b - 2}\int_{m_i - \frac{\Delta}{2}}^{m_i + \frac{\Delta}{2}} \left(\frac{\ln\left(\frac{2-\alpha}{\alpha}\right)}{2(1-\alpha)}\right)^2 \cdot \sech^4\left(\frac{\ln\left(\frac{2-\alpha}{\alpha}\right)}{\Delta}(x - m_i)\right) \cdot \frac{1}{u-l} dx \\
&= \sum_{i=0}^{2^b-2} \int_{-\frac{\Delta}{2}}^{\frac{\Delta}{2}} \left(\frac{\beta}{2(1-\alpha)}\right)^2 \sech^4\left(\frac{\beta}{\Delta} x\right) dx \\
&= \frac{1}{\Delta} \int_{-\frac{\beta}{2}}^{\frac{\beta}{2}} \left(\frac{\beta}{2(1-\alpha)}\right)^2 \cdot  \frac{\Delta}{\beta} \cdot \sech^4(x) dx \\
&= \frac{\beta}{4(1-\alpha)^2} \int_{-\frac{\beta}{2}}^{\frac{\beta}{2}} \sech^4(x) dx \\
&= \frac{\beta}{4(1-\alpha)^2}\left(2\tanh\left(\frac{\beta}{2}\right) - \frac{2}{3}\tanh^3\left(\frac{\beta}{2}\right)\right) \\
&= \frac{\beta}{4(1-\alpha)^2}\left(2(1-\alpha) - \frac{2}{3}(1-\alpha)^3\right) = \frac{\ln\left(\frac{2-\alpha}{\alpha}\right) \cdot (3 - (1-\alpha)^2)}{6(1-\alpha)}.
\end{aligned}
\end{equation}
It then follows from the definition of variance,~\eqref{eq:dsq-first-moment} and~\eqref{eq:dsq-second-moment} that
\begin{equation*}
\Var[\gdsq(x;\alpha)] = \E[\gdsq^2(x;\alpha)] - (\E[\gdsq(x;\alpha)])^2 = \frac{\ln\!\left(\frac{2-\alpha}{\alpha}\right)
\left(3-(1-\alpha)^2\right)}{6(1-\alpha)} - 1.
\end{equation*}
For $N = 1$, the RFS gradient is given as for all $x\in[l, u]$,
\begin{equation}\label{eq:RFS-grad-modified}
g_{\emph{\algacro{}}}(x) = \frac{1 - \sqrt{2}\pi A\cos\left(\pi\left(\frac{x}{\Delta} + \left\lfloor\frac{x}{\Delta}\right\rceil\right)\right)}{1 + \sqrt{2}\pi A\cos\left(\pi\left(\frac{x}{\Delta} + \left\lfloor\frac{x}{\Delta}\right\rceil\right)\right)} = \frac{1 - c\cdot\cos\left(\pi\left(\frac{x}{\Delta} - \left\lfloor\frac{x}{\Delta}\right\rceil\right)\right)}{1 + c\cdot \cos\left(\pi\left(\frac{x}{\Delta} - \left\lfloor\frac{x}{\Delta}\right\rceil\right)\right)}.
\end{equation}
\paragraph{RFS Expectation.} Using~\eqref{eq:RFS-grad-modified}, the change of variable trick ($\theta = \frac{x}{\Delta} - \left\lfloor\frac{x}{\Delta}\right\rceil$), the fact that range $[l,u]$ has $2^b-1$ interval with length $\Delta$, and Lemma~\ref{lem:useful-integrals}(i) that
\begin{equation}\label{eq:RFS-first-moment}
\begin{aligned}
\E[g_{\emph{\algacro{}}}(x;A)] &= \int_{l}^u g_{\emph{\algacro{}}}(x) \cdot \frac{1}{u-l} dx \\
&= \sum_{i=0}^{2^b-3} \int_{m_i}^{m_{i+1}} g_{\emph{\algacro{}}}(x) \cdot \frac{1}{u-l} dx + \int_{l}^{l+\frac{\Delta}{2}} g_{\emph{\algacro{}}}(x) \cdot \frac{1}{u-l} dx + \\
& \quad \quad \int_{u-\frac{\Delta}{2}}^{u} g_{\emph{\algacro{}}}(x) \cdot \frac{1}{u-l} dx \\
&= \sum_{i=0}^{2^b-3} \int_{-\frac{\pi}{2}}^{\frac{\pi}{2}} \frac{1- c\cdot \cos(\theta)}{1+ c\cdot \cos(\theta)} \cdot \frac{\Delta}{\pi(u-l)} d\theta + \int_{0}^{\frac{\pi}{2}} \frac{1- c\cdot \cos(\theta)}{1+ c\cdot \cos(\theta)} \cdot \frac{\Delta}{\pi(u-l)} d\theta + \\
& \quad \int_{-\frac{\pi}{2}}^{0} \frac{1- c\cdot \cos(\theta)}{1+ c\cdot \cos(\theta)} \cdot \frac{\Delta}{\pi(u-l)} d\theta \\
&= \frac{(2^b - 1)\Delta}{u-l} \cdot \frac{1}{\pi} \int_{-\frac{\pi}{2}}^{\frac{\pi}{2}} \frac{1- c\cdot \cos(\theta)}{1+ c\cdot \cos(\theta)} d\theta \\
&= \frac{1}{\pi} \int_{-\frac{\pi}{2}}^{\frac{\pi}{2}} \frac{1- c\cdot \cos(\theta)}{1+ c\cdot \cos(\theta)} d\theta = \frac{1}{\pi} \int_{-\frac{\pi}{2}}^{\frac{\pi}{2}} \left(\frac{2}{1 + c\cos\theta} - 1\right) d\theta = \frac{8}{\pi\sqrt{1-c^2}} \arctan\left(\sqrt{\frac{1-c}{1+c}}\right) - 1.
\end{aligned}
\end{equation}
\paragraph{RFS Variance.} Using the change of variable trick ($\theta = \frac{x}{\Delta} - \left\lfloor\frac{x}{\Delta}\right\rceil$), the fact that range $[l,u]$ has $2^b-1$ interval with length $\Delta$, and Lemma~\ref{lem:useful-integrals}(i)-(ii) that
\begin{equation}\label{eq:RFS-second-moment}
\begin{aligned}
 & \ \E[g_{\emph{\algacro{}}}^2(x;A)] \\
=& \ \int_{l}^u g_{\emph{\algacro{}}}^2(x) \cdot \frac{1}{u-l} dx \\
=& \ \sum_{i=0}^{2^b-3} \int_{m_i}^{m_{i+1}} g_{\emph{\algacro{}}}^2(x) \cdot \frac{1}{u-l} dx + \int_{l}^{l+\frac{\Delta}{2}} g_{\emph{\algacro{}}}^2(x) \cdot \frac{1}{u-l} dx + \int_{u-\frac{\Delta}{2}}^{u} g_{\emph{\algacro{}}}^2(x) \cdot \frac{1}{u-l} dx \\
=& \ \sum_{i=0}^{2^b-3} \int_{-\frac{\pi}{2}}^{\frac{\pi}{2}} \left(\frac{1- c\cdot \cos(\theta)}{1+ c\cdot \cos(\theta)}\right)^2 \cdot \frac{\Delta}{\pi(u-l)} d\theta + \int_{0}^{\frac{\pi}{2}} \left(\frac{1- c\cdot \cos(\theta)}{1+ c\cdot \cos(\theta)}\right)^2 \cdot \frac{\Delta}{\pi(u-l)} d\theta + \\
& \ \int_{-\frac{\pi}{2}}^{0} \left(\frac{1- c\cdot \cos(\theta)}{1+ c\cdot \cos(\theta)}\right)^2 \cdot \frac{\Delta}{\pi(u-l)} d\theta \\
=& \ \frac{(2^b - 1)\Delta}{\pi(u-l)} \int_{-\frac{\pi}{2}}^{\frac{\pi}{2}} \left(\frac{1- c\cdot \cos(\theta)}{1+ c\cdot \cos(\theta)}\right)^2 d\theta \\
=& \ \frac{1}{\pi} \int_{-\frac{\pi}{2}}^{\frac{\pi}{2}} \left(\frac{1- c\cdot \cos(\theta)}{1+ c\cdot \cos(\theta)}\right)^2 d\theta \\
=& \ \frac{1}{\pi} \int_{-\frac{\pi}{2}}^{\frac{\pi}{2}} \frac{4}{(1 + c \cdot \cos\theta)^2} - \frac{4}{1 + c \cdot \cos\theta} + 1 \ d\theta \\
=& \ \frac{16}{\pi(1-c^2)^{3/2}}
\arctan\!\left(\sqrt{\frac{1-c}{1+c}}\right)
- \frac{8c}{\pi(1-c^2)} + 1 - \frac{16}{\pi\sqrt{1-c^2}}
\arctan\!\left(\sqrt{\frac{1-c}{1+c}}\right).
\end{aligned}
\end{equation}
It then follows from~\eqref{eq:RFS-first-moment} and~\eqref{eq:RFS-second-moment} that
\begin{equation*}
\begin{aligned}
& \ \Var[g_{\emph{\algacro{}}}(x;A)] \\
=& \ \E[g_{\emph{\algacro{}}}^2(x;A)] - \left(\E[g_{\emph{\algacro{}}}(x;A)]\right)^2 \\
=& \ \frac{16c^2}{\pi(1-c^2)^{3/2}}
\arctan\!\left(\sqrt{\frac{1-c}{1+c}}\right)
- \frac{8c}{\pi(1-c^2)} + 1
- \left(
\frac{8}{\pi\sqrt{1-c^2}}
\arctan\!\left(\sqrt{\frac{1-c}{1+c}}\right) - 1
\right)^2.
\end{aligned}
\end{equation*}
\end{proof}

Now, we are ready to prove Theorem~\ref{thm:asymptotic_dsq}. For ease of reading, we restate the theorem as follows.
\begin{theorem}
Let $g_{\emph{DSQ}}(\cdot;\alpha)$ and $g_{\emph{\algacro{}}}(\cdot;A)$ be the gradient surrogates of DSQ and \algacro{}, parameterized by $\alpha > 0$ and $A\in \left(0, 1/(\sqrt{2}\pi)\right)$, respectively. Let random variable $x$ be uniformly distributed on the interval $[l,u]$, i.e., $x \sim U(l,u)$. Consider the asymptotic regimes in which the surrogate functions move close to the rounding function. Then, the limits of the expectations satisfy
\begin{equation*}
\begin{aligned}
\lim_{\alpha \to 0^+}
\E_{x \sim U(l,u)}\!\left[g_{\emph{DSQ}}(x;\alpha)\right]
&= 1, \lim_{A \to \left(1/(\sqrt{2}\pi)\right)^-}
\E_{x \sim U(l,u)}\!\left[g_{\emph{\algacro{}}}(x;A)\right]
&= 4/\pi - 1,
\end{aligned}
\end{equation*}
and the limits of the variances satisfy
\begin{equation*}
\begin{aligned}
\lim_{\alpha \to 0^+}
\Var_{x \sim U(l,u)}\!\left[g_{\emph{DSQ}}(x;\alpha)\right]
&= \infty,
\lim_{A \to \left(1/(\sqrt{2}\pi)\right)^-}
\Var_{x \sim U(l,u)}\!\left[g_{\emph{\algacro{}}}(x;A)\right]
&= 16/(3\pi) - 16/\pi^2.
\end{aligned}
\end{equation*}
\end{theorem}
\begin{proof}[Proof of Theorem~\ref{thm:asymptotic_dsq}]
We establish each limit separately, drawing upon the closed-form expressions derived in Lemma~\ref{lem:exp-var}. Throughout, we denote $c = \sqrt{2}\pi A$ and note that as $A \to \left(\frac{1}{\sqrt{2}\pi}\right)^-$, we have $c \to 1^{-}$.

\textbf{DSQ expectation limit.}
From Lemma~\ref{lem:exp-var}, the expected value of the DSQ gradient satisfies
$\E_{x \sim U(l,u)}[\gdsq(x)] = 1$ for all $\alpha \in (0,1)$. Since this identity is independent of $\alpha$, it follows that
\begin{equation*}
\lim_{\alpha \to 0^+} \E[\gdsq(x;\alpha)] = 1.
\end{equation*}

\paragraph{RFS expectation limit.} From Lemma~\ref{lem:exp-var}, the expectation of the RFS gradient is given by
\begin{equation*}
\E_{x \sim U(l,u)}[g_{\emph{\algacro{}}}(x;A)] = \frac{8}{\pi\sqrt{1-c^2}} \arctan\left(\sqrt{\frac{1-c}{1+c}}\right) - 1.
\end{equation*}
It then follows from the fact that $\lim_{x \to 0} \frac{\arctan(x)}{x} = 1$ that
\begin{equation}\label{eq:T2c-limit}
\begin{aligned}
\lim_{A \to \left(\frac{1}{\sqrt{2}\pi}\right)^-} \E[g_{\emph{\algacro{}}}(x)] &= \lim_{c \to 1^-} \frac{8}{\pi\sqrt{1-c^2}} \arctan\left(\sqrt{\frac{1-c}{1+c}}\right) - 1 \\
&= \lim_{c \to 1^{-}} \frac{\arctan\left(\sqrt{\frac{1-c}{1+c}}\right)}{\left(\sqrt{\frac{1-c}{1+c}}\right)} \cdot \frac{8}{\pi\sqrt{1-c^2}} - 1 = \frac{4}{\pi} - 1.
\end{aligned}
\end{equation}

\paragraph{DSQ variance limit.}
From Lemma~\ref{lem:exp-var}, the variance of the DSQ gradient is given by
\begin{equation}\label{eq:dsq-variance}
\Var_{x \sim U(l,u)}[\gdsq(x;\alpha)] = \frac{\ln\left(\frac{2-\alpha}{\alpha}\right)\bigl(3 - (1-\alpha)^2\bigr)}{6(1-\alpha)} - 1.
\end{equation}
We first analyze the asymptotic behavior of each factor as $\alpha \to 0^{+}$ as follows.
\begin{equation}\label{eq:useful-limits}
\begin{aligned}
\lim_{\alpha \to 0^+}\ln\left(\frac{2-\alpha}{\alpha}\right) = +\infty, \lim_{\alpha \to 0^+} (1-\alpha) = 1, \lim_{\alpha \to 0^+} (3 - (1-\alpha)^2) = 2.
\end{aligned}
\end{equation}
Combining~\eqref{eq:dsq-variance} and~\eqref{eq:useful-limits} allows us to have that
\begin{equation*}
\lim_{\alpha \to 0^{+}} \Var[\gdsq(x;\alpha)] = \lim_{\alpha \to 0^{+}} \frac{\ln\left(\frac{2-\alpha}{\alpha}\right)\bigl(3 - (1-\alpha)^2\bigr)}{6(1-\alpha)} - 1= +\infty.
\end{equation*}
\paragraph{RFS variance limit.} From Lemma~\ref{lem:exp-var}, the variance of the RFS gradient is given by
\begin{equation*}
\begin{aligned}
& \ \Var_{x \sim U(l,u)}[g_{\emph{\algacro{}}}(x;A)] \\
=& \ \underbrace{\frac{16c^2}{\pi(1-c^2)^{3/2}}
\arctan\!\left(\sqrt{\frac{1-c}{1+c}}\right)
- \frac{8c}{\pi(1-c^2)}}_{T_1(c)} + 1
- \underbrace{\left(
\frac{8}{\pi\sqrt{1-c^2}}
\arctan\!\left(\sqrt{\frac{1-c}{1+c}}\right) - 1
\right)^2}_{T_2(c)}.
\end{aligned}
\end{equation*}
We note that $\lim_{c \to 1^-} T_2(c)$ has been derived in~\eqref{eq:T2c-limit}. To this end, it remains to compute $\lim_{c \to 1^-} T_1(c)$. Let $u^2 = \frac{1-c}{1+c}$ and this implies that
\begin{equation}\label{eq:c-u-relation}
c = \frac{1-u^2}{1+u^2} \text{ and } 1-c^2 = \frac{4u^2}{(1+u^2)^2}.
\end{equation}
Then, using~\eqref{eq:c-u-relation} and Taylor series expansion of function $\arctan(x)$ at $x= 0$, we have that
\begin{equation}\label{eq:T1c-limit}
\begin{aligned}
\lim_{c \to 1^-} T_1(c) =\;& \lim_{u \to 0^+} \frac{16(1-u^2)^2}{\pi\,8u^3}\arctan(u)
-
\frac{8\left(\frac{1-u^2}{1+u^2}\right)}{\pi\left(\tfrac{4u^2}{(1+u^2)^2}\right)} \\
=\;&
\lim_{u \to 0^+}
\frac{16(1-u^2)^2(1+u^2)}{\pi\,8u^3}
\left(u - \frac{u^3}{3} + O(u^5)\right)
-
\frac{8(1-u^2)(1+u^2)}{4\pi u^2} \\
=\;&
\lim_{u \to 0^+}
\frac{16(1-u^2)^2(1+u^2)u}{24\pi}
-
\frac{8(1-u^2)(1+u^2)}{4\pi u^2} \\
=\;&
\lim_{u \to 0^+}
\frac{2(1-u^2-u^4+u^6)}{3\pi} - \frac{2(1-2u^2+u^4)}{\pi u^2} \\
=\;&
\lim_{u \to 0^+}
\left(-\frac{8}{3\pi} + O(u^2)\right) = -\frac{8}{3\pi}.
\end{aligned}
\end{equation}
Combining~\eqref{eq:T2c-limit} and~\eqref{eq:T1c-limit} allows us to have that
\begin{equation*}
\lim_{A \to \left(\frac{1}{\sqrt{2}\pi}\right)^-}
\Var_{x \sim U(l,u)}\!\left[g_{\emph{\algacro{}}}(x;A)\right] = \lim_{c \to 1^-} T_1(c) + 1 - T_2(c) = \frac{16}{3\pi} - \frac{16}{\pi^2}.
\end{equation*}
\end{proof}

\begin{equation}\label{eq:rdfs_M}
\frac{\partial x_q}{\partial x} = \frac{
1 - A\sqrt{2}\pi
\cos\!\left(\pi(x + x_q)\right)
}{
1 + A\sqrt{2}\pi
\cos\!\left(\pi(x + x_q)\right)
}.
\end{equation}

\begin{equation}\label{eq:rdfs_M}
\frac{\partial x_q}{\partial x}
=
\frac{
1 - A\sqrt{2}\pi
\sum_{m=0}^{M}
\frac{(-1)^m}{2m+1}
\cos\!\left((2m+1)\pi(x + x_q)\right)
}{
1 + A\sqrt{2}\pi
\sum_{m=0}^{M}
\frac{(-1)^m}{2m+1}
\cos\!\left((2m+1)\pi(x + x_q)\right)
}
\end{equation}

\begin{equation*}
t = (x + x_q)/\sqrt{2}
\end{equation*}

\end{document}